%% file: paper_arxiv.tex
\documentclass[letterpaper]{article} 
\usepackage[preprint]{aaai2027}  
\usepackage[hyphens]{url}  
\usepackage{graphicx} 
\usepackage{natbib}  
\usepackage{caption} 
\usepackage{amsmath}
\usepackage{amssymb}
\usepackage{booktabs}
\usepackage{array}
\usepackage{multirow}
\title{Beyond Error Detection: Uncertainty Reveals Repairability at Tool-Selection Boundaries}
\author{Wenrui Xu}
\affiliations{Peking University}

\usepackage{fix-cm,longtable,needspace,fancyhdr}
\definecolor{reviewblue}{RGB}{0,70,185}
\newif\ifmarkchanges
\makeatletter
\DeclareRobustCommand{\reviewadd}[1]{\ifmarkchanges{\if@nobreak\leavevmode\fi\color{reviewblue}#1}\else#1\fi}
\makeatother
\expandafter\def\csname arxivnewbib@gupta2024cascades\endcsname{}
\expandafter\def\csname arxivnewbib@ye2026functioncalling\endcsname{}

\AtBeginDocument{%
  \let\arxivoriginalbibitem\bibitem
  \renewcommand{\bibitem}[2][]{%
    \color{black}%
    \ifmarkchanges\ifcsname arxivnewbib@#2\endcsname\color{reviewblue}\fi\fi
    \arxivoriginalbibitem[#1]{#2}}
}
\markchangesfalse
\begin{document}
\maketitle
\setlength{\footskip}{66pt}
\pagestyle{plain}
\thispagestyle{plain}

\input{paper_body}

\clearpage
\bibliography{references_v4}
\color{black}
\input{arxiv_appendix_layout}

\input{appendix}
\end{document}

%% file: paper_body.tex
\begin{abstract}
LLM agents that use tools increasingly rely on escalation guided by uncertainty to
decide when a stronger LLM should replace a base LLM's action. However,
uncertainty indicates where intervention may be needed, not whether it will
help: replacement may Repair an error, repeat the same failure, preserve a
correct action, or Damage it.
At explicit tool selection boundaries, uncertainty contains transition
information beyond error likelihood. We decompose escalation value
into error opportunity, conditional Repair rate among base errors, conditional
Damage rate among base-correct decisions, and the resulting
Repair minus Damage Net mass. With LoTIS (\emph{Logit-based Tool-selection
Intrinsic Signal}), a set of four boundary measures derived from logits,
we examine three base LLMs and two strong LLMs across three agent
tool selection benchmarks. Regions of high uncertainty contain more base errors, and those
errors have higher conditional Repair rates under strong LLMs. Repair mass
consequently grows faster than Damage mass, yielding increasingly positive Net
mass.
A lightweight LoTISGate retains substantial escalation gains under held-out
strong-token budgets while reducing strong model usage. An error-only transition ablation shows
that early-budget utility is not fully explained by error concentration alone.
Tool boundary uncertainty therefore indicates not only base model failure risk,
but also the likely value of replacing the selected action.
\end{abstract}

\begin{links}
  \link{Code}{https://github.com/turainXW/LoTIS}
\end{links}

\section{Introduction}

LLM agents that use tools turn predictions into concrete actions by
coupling language models with reasoning--action loops, external modules, and
large API collections
\citep{karpas2022mrkl,yao2023react,schick2023toolformer,
patil2023gorilla,li2023apibank}. Each tool selection decision can trigger
evidence retrieval or an API call and redirect the subsequent trajectory. When a base
model appears uncertain, a system can replace its choice with a stronger
model's action before execution. Such replacement is not inherently
beneficial: the stronger model may correct an incorrect choice, repeat the same
mistake, preserve a correct decision, or overwrite it with an error.

Uncertainty provides a natural signal for allocating additional computation.
Existing selective-prediction and LLM uncertainty methods show that confidence
and uncertainty can identify unreliable outputs and improve computation
allocation \citep{hendrycks2017baseline,kadavath2022language,
farquhar2024semanticentropy}. Escalation, however, differs from prediction or
rejection: base model error risk identifies an opportunity for intervention,
whereas escalation value depends on the transition induced by replacing the
action.

\begin{figure*}[t]
\centering
\includegraphics[width=\textwidth]{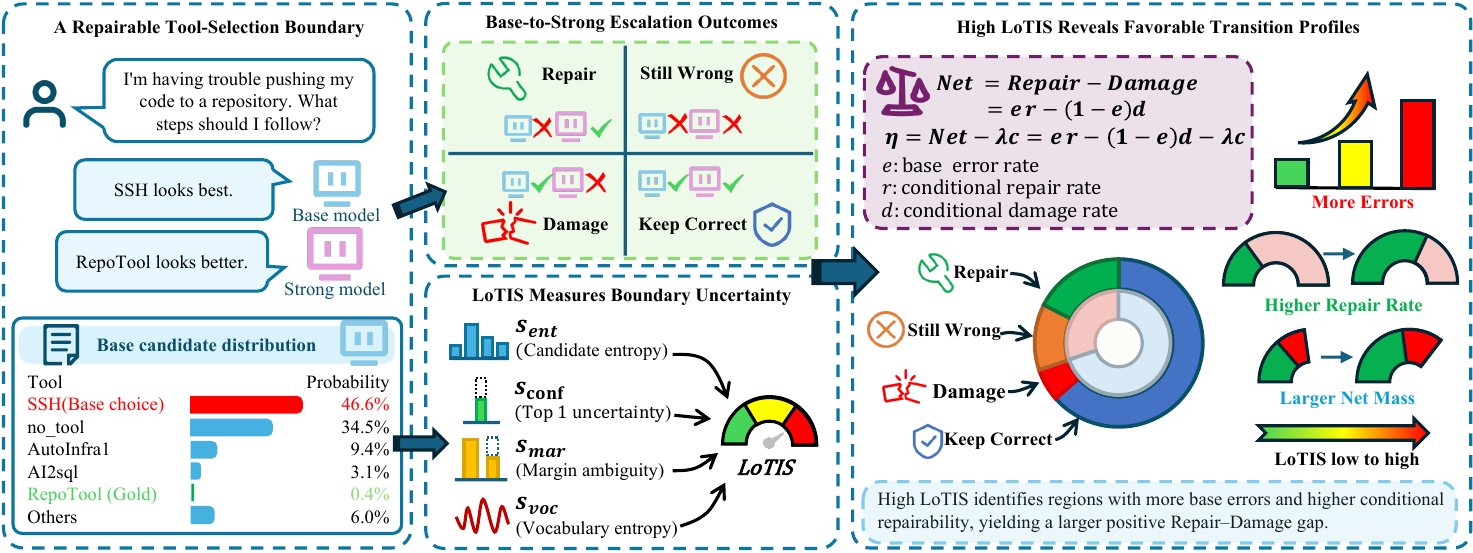}
\caption{What tool selection boundary uncertainty reveals for base-to-strong escalation. A MetaTool Repair case anchors the four outcomes and four LoTIS signals. Higher LoTIS regions contain more base errors, exhibit higher conditional Repair rates, and show a wider Repair--Damage gap.}
\label{fig:lotis-mechanism}
\end{figure*}

Replacement has four observable outcomes. \emph{Repair}
changes a wrong base action into a correct strong action; \emph{Still-Wrong}
leaves the decision incorrect; \emph{Keep-Correct} preserves a correct base
action; and \emph{Damage} replaces it with an error. Two regions with the same
base-error rate can therefore have different escalation value because their
conditional Repair and Damage rates differ. The relevant question is not only
whether uncertainty predicts base failure, an established property, but
whether it also organizes these base-to-strong transitions.

Tool selection provides a measurable setting for this question. Before
arguments are generated or a tool is executed, an agent must select an action
identity from an explicit candidate set. This exposes a comparable local action
boundary, while the base action, strong action, and gold identity make the
replacement outcome observable. This setting separates error opportunity,
conditional Repair rates among base errors, and conditional Damage rates among base-correct
decisions; their realized masses determine Net gain. The resulting question is
whether uncertain regions contain not only more errors, but also errors that
are more amenable to strong model correction.

LoTIS (\emph{Logit-based Tool-selection Intrinsic Signal}) provides a
logit-based view of this boundary. Four signals capture complementary aspects of uncertainty:
dispersion across candidate tools, uncertainty in the top choice,
competition between the leading candidates, and dispersion in the
next-token vocabulary distribution. Across three
base models, three datasets, and two strong models, LoTIS recovers the established uncertainty--error
relation and reveals a second pattern: conditional Repair also rises among base
errors. The association remains after adjusting for candidate
geometry and source, and the resulting regions exhibit increasingly positive
Repair minus Damage Net mass. A held-out budget evaluation further shows that
this transition ordering can guide selective escalation, while an error-only
transition ablation isolates early-budget utility beyond error concentration.

\subsection{Contributions}

\begin{enumerate}
\item We formalize the \textbf{Repair/Damage transition} induced by replacing a
base model tool choice and relate it to error opportunity, conditional
transition rates, realized outcome masses, and strong model cost.

\item \textbf{LoTIS} reveals that tool selection uncertainty stratifies
repairability among base errors and identifies positive Repair minus Damage
regions across sources and strong models, exposing transition structure beyond
error likelihood.

\item A fixed \textbf{LoTISGate} uses this ordering to guide selective
escalation under held-out strong-token budgets. An error-only transition
ablation isolates utility beyond error concentration. The increase in
conditional Repair also appears under external uncertainty scores based on
model risk assessment \citep{glm2025glm45} and disagreement among models.
\end{enumerate}

\section{Related Work}

Tool-use systems and benchmarks study how language model agents select actions
from explicit tool spaces, including learned tool invocation, large API
inventories, function calling, and stateful interaction
\citep{schick2023toolformer,hao2023toolkengpt,li2023apibank,qin2024toollm,
huang2023metatool,guo2024stabletoolbench,liu2025toolace,patil2025bfcl,
lu2024toolsandbox}. Tool selection, candidate construction, and retrieval
further determine which tools are considered when the model acts
\citep{jia2026autotool,molfetta2025ports}. These lines of work primarily seek to
improve tool availability and select the correct action before execution. We
consider the subsequent intervention: after a base agent has committed to a
tool identity, whether replacing that action with a strong model's choice produces a
beneficial transition.

Intervention by a strong model has become a common strategy for improving language
model reliability. Cascades invoke stronger models when a cheaper model is
insufficient, while verifiers, critics, and LLM judges evaluate or refine an
existing decision
\citep{chen2023frugalgpt,dekoninck2025unified,jitkrittum2026universal,
jung2025trust,cobbe2021training,lightman2023verify,zheng2023judging}.
Within tool use, reliability diagnostics, reranking, self-verification, and
critique similarly seek to improve uncertain or erroneous calls
\citep{xu2025alignment,faghih2025toolpreferences,huang2025critictool,
yakovlev2024toolkenplus,mekala2024toolverifier}.
These methods show that strong model intervention can improve aggregate
accuracy, agreement, or cost--performance trade-offs, but they do not usually
separate Repair from Damage. Our transition view distinguishes the two effects
of replacing a concrete action: correcting an incorrect decision and damaging
an already correct one.

Uncertainty estimation traditionally identifies unreliable predictions.
Selective prediction and calibration use confidence or uncertainty to reject
likely errors \citep{hendrycks2017baseline,guo2017calibration,
geifman2017selective,geifman2019selectivenet}. LLM studies extend this view
through token confidence, semantic uncertainty, self-consistency, and black-box
consistency checks \citep{kadavath2022language,farquhar2024semanticentropy,
manakul2023selfcheckgpt,wang2023selfconsistency}. These approaches establish
uncertainty as a predictor of base model reliability. Escalation introduces a
different objective: replacing an uncertain action is valuable only if the
replacement yields a favorable transition. We therefore study whether
uncertainty organizes conditional Repair among base errors and conditional
Damage among base-correct decisions, in addition to base error risk.

Cost-aware routing and cascading allocate model capacity using confidence,
disagreement, preference data, or learned quality estimates
\citep{chen2023frugalgpt,ong2025routellm,kolawole2024abc,
dekoninck2025unified,jitkrittum2026universal,jung2025trust}. \citet{ye2026functioncalling} study uncertainty estimation for function calling
and use it for selective execution. \citet{gupta2024cascades} study
model cascading guided by uncertainty with calibrated heuristic and learned
routing rules. Building on these approaches, we examine how tool selection
uncertainty relates to the outcomes of replacing a base model action. LoTIS
provides a measurement tool for distinguishing error concentration from
conditional repairability, while LoTISGate tests whether this ordering
supports budgeted escalation.

\section{Method}

\subsection{Escalation as an Action Transition}

Escalation replaces an action rather than merely revising its confidence.
Uncertainty alone therefore does not determine escalation value: replacing an
uncertain action may correct an error, repeat the failure, preserve a correct
decision, or introduce a new error. These outcomes define an action transition.

For an input \(X\), let \(\mathcal{A}(X)\) be a finite option or action set and
let \(Y(X)\subseteq\mathcal{A}(X)\) be the acceptable gold set. A base model
selects \(a_b\in\mathcal{A}(X)\), and a strong model selects
\(a_s\in\mathcal{A}(X)\). Define
\begin{equation}
\begin{aligned}
C_b&=\mathbf{1}[a_b\in Y(X)],\\
C_s&=\mathbf{1}[a_s\in Y(X)].
\end{aligned}
\end{equation}
The escalation gain per decision is \(\Delta=C_s-C_b\). Its two
accuracy-changing transitions are
\begin{equation}
\begin{aligned}
R&=\mathbf{1}[C_b=0,C_s=1],\\
D&=\mathbf{1}[C_b=1,C_s=0].
\end{aligned}
\end{equation}
Repair has \(\Delta=+1\), whereas Damage has \(\Delta=-1\). Still-Wrong,
\((C_b,C_s)=(0,0)\), and Keep-Correct, \((C_b,C_s)=(1,1)\), both have zero
gain. Thus \(\Delta=R-D\), and \textbf{Net} is the aggregate Repair count minus
Damage count. This transition view distinguishes the likelihood of a base
failure from the consequence of replacing its action.

\subsection{Repair/Damage Decomposition of Escalation Value}

Regional escalation value depends on three quantities. Let \(O\) denote the
boundary information available before the strong model is
called; it cannot include the strong output or gold label. We define
\begin{equation}
\begin{aligned}
e(O)&=\Pr(C_b=0\mid O),\\
r(O)&=\Pr(C_s=1\mid C_b=0,O),\\
d(O)&=\Pr(C_s=0\mid C_b=1,O).
\end{aligned}
\end{equation}
Here \(e(O)\) is the base-error likelihood and therefore the opportunity for
Repair. The conditional Repair rate \(r(O)\) measures how much of that
opportunity the strong model can recover, while the conditional Damage rate
\(d(O)\) measures how often replacement overturns a base-correct action.
Across boundary regions, the two rates need not vary independently because both
depend on the same strong model and candidate structure.

To connect these factors to observed uncertainty regions, let \(Q\) denote a
region in the space of observable boundary states \(O\), with base-error rate \(e_Q\), conditional Repair
rate \(r_Q\), and conditional Damage rate \(d_Q\). Its realized outcome masses
and Net mass excluding cost are
\begin{equation}
\begin{aligned}
m_R(Q)&=e_Qr_Q=\Pr(R=1\mid O\in Q),\\
m_D(Q)&=(1-e_Q)d_Q=\Pr(D=1\mid O\in Q),\\
\operatorname{Net}(Q)&=m_R(Q)-m_D(Q).
\end{aligned}
\label{eq:region-masses}
\end{equation}
We call \(m_R(Q)\) the \textbf{Repair mass} and \(m_D(Q)\) the
\textbf{Damage mass}. The rates \(r_Q\) and \(d_Q\) use the base-wrong and
base-correct subpopulations as their respective denominators; both masses use
all decisions in \(Q\). This distinction lets error opportunity and conditional
transition behavior contribute separately to Net.

To account for strong model cost, we evaluate transition gains under held-out
strong-token budgets.

\subsection{LoTIS: Measuring Boundary Ambiguity}

To examine whether uncertainty organizes these transition components, LoTIS
measures ambiguity where the base model selects one tool from an explicit
candidate set. Natural tool and function names may span multiple tokens. For
candidate \(j\) at decision \(i\), with name
\(t_{ij}=(u_{ij1},\ldots,u_{ijL_{ij}})\), we define \(z_{ij}\) as its
teacher-forced mean token log probability:
\begin{equation}
z_{ij}=\frac{1}{L_{ij}}\sum_{\ell=1}^{L_{ij}}
\log p(u_{ij\ell}\mid x_i,u_{ij,<\ell}).
\label{eq:candidate-sequence-score}
\end{equation}
The candidate scores are then normalized over the \(K\) candidates:
\begin{equation}
p_{ij}=\frac{\exp(z_{ij})}{\sum_{k=1}^{K}\exp(z_{ik})}.
\label{eq:candidate-softmax}
\end{equation}
The base action is \(b_i=\arg\max_j z_{ij}\). Boundary ambiguity appears in four
measurable forms: candidate entropy measures competition over
tools, top-choice uncertainty measures confidence in the leading action,
margin ambiguity measures local confusion between the top candidates, and
vocabulary entropy measures uncertainty in the underlying next-token
distribution. They define
\begin{equation}
\phi_{\mathrm{LoTIS}}(x_i)=[s_{\mathrm{ent}},s_{\mathrm{conf}},s_{\mathrm{mar}},s_{\mathrm{voc}}],
\label{eq:lotis-vector}
\end{equation}
with all components oriented so larger values indicate a more ambiguous
decision boundary.
\(p_{ij}\) is the candidate set softmax over the \(K\) tools,
\(p_{i(1)}\) and \(p_{i(2)}\) are the largest two candidate probabilities, and
\(q_{iv}\) is the full-vocabulary softmax at the first candidate name token
position: the next-token distribution immediately after the shared prompt and
before any candidate name token is supplied. The resulting signals are
available for every base model record in the main study:
\begin{equation}
\begin{aligned}
s_{\mathrm{ent}} &= -\frac{1}{\log K}\sum_j p_{ij}\log p_{ij},
& s_{\mathrm{conf}} &= 1-p_{i(1)},\\
s_{\mathrm{mar}} &= 1-(p_{i(1)}-p_{i(2)}),
& s_{\mathrm{voc}} &= -\sum_v q_{iv}\log q_{iv}.
\end{aligned}
\label{eq:lotis-signals}
\end{equation}
The first three signals use the candidate set softmax;
\(s_{\mathrm{voc}}\) uses the vocabulary softmax after the prompt.
The LoTIS family is the vector in Eq.~\ref{eq:lotis-vector}; when a scalar
ordering is required, we average protocol-specific percentile ranks of its four
components. We retain all four because their relative strength varies across
models and sources.

Standard uncertainty analysis predicts more base model errors at ambiguous
tool selection boundaries. We test whether the same ordering also appears in
conditional Repair and realized Repair--Damage value. The distinction is
necessary because error concentration determines how many Repair opportunities
are available, whereas the conditional transitions determine whether the
strong model converts those opportunities into accuracy gains.

\textbf{H1: Error concentration.}
Higher LoTIS regions should have higher base model error rates. This recovers
the conventional role of uncertainty as a signal of unreliable decisions and
establishes the error opportunity available to escalation.

\textbf{H2: Conditional repairability.}
Among base-wrong decisions, higher LoTIS regions should have higher Repair
rates under the strong model. Because this comparison conditions on the base
model already being wrong, any increase reflects a change in the composition
of errors rather than a mechanical consequence of placing more errors in the
high LoTIS region.

\textbf{H3: Favorable transition profile.}
After base-correct decisions are included, the increase in Repair mass should
outpace the corresponding Damage mass, producing a larger Net mass in
higher LoTIS regions. This hypothesis combines error opportunity, conditional
Repair, and conditional Damage into the transition quantity that determines
the value of escalation.

H1--H3 separate error concentration, conditional Repair, and realized Net.
LoTISGate evaluates the resulting ranking under held-out strong-token budgets.

\begin{figure*}[t]
\centering
\includegraphics[width=0.98\textwidth,height=0.27\textheight,keepaspectratio]{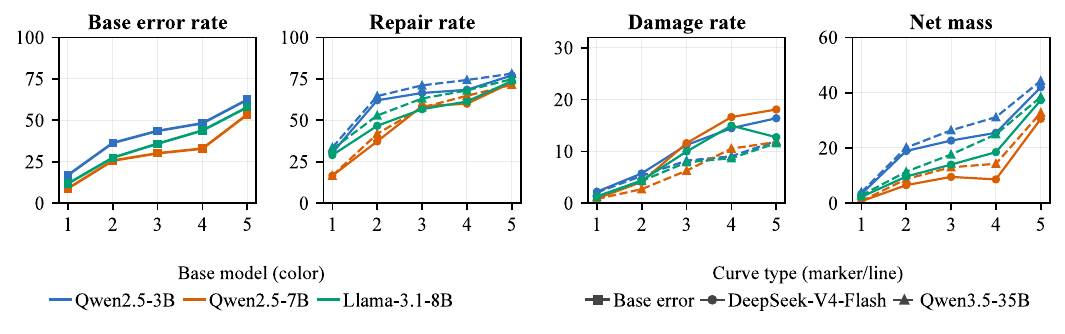}
\caption{Full population LoTIS transition profiles. Curves use global equal-count quintiles after percentile-normalizing and averaging the four signals over the pooled sources. Base-error rate is shown once per base model; Repair and Damage rates condition on base-wrong and base-correct decisions, respectively; Net mass is Repair mass minus Damage mass over all decisions in the bin.}
\label{fig:lotis-mechanism-curves}
\end{figure*}

\subsection{LoTISGate under Strong-Token Budgets}

We then test whether this ordering guides selective escalation under limited
strong model budgets. LoTISGate learns no
router weights: it ranks the four LoTIS signals by percentile, averages them into
a scalar score \(g_{\mathrm{L}}(x)\), and escalates when
\(G_\tau(x)=\mathbf{1}[g_{\mathrm{L}}(x)\ge\tau]\). Let \(a_b(x)\) be the
base action and \(a_s(x)\) the strong action over the same candidate set. The
final action is
\begin{equation}
 a_{\mathrm{final}}(x)=
 \begin{cases}
 a_b(x), & G_\tau(x)=0,\\
 a_s(x), & G_\tau(x)=1.
 \end{cases}
 \label{eq:lotisgate-final-action}
\end{equation}
LoTISGate uses thresholds per source calibrated to strong-token targets
to evaluate the uncertainty ordering on held-out decisions. The transition
decomposition describes the resulting Repair and Damage; Net is their count
difference.

\section{Experiments}

The experiments follow H1--H3: H1 measures the uncertainty--error relation, H2
examines conditional Repair within base errors, and H3 measures realized
Repair--Damage value. We then test whether the resulting ordering supports
selective escalation under a held-out strong-token budget.

\subsection{Sources and Models}

The datasets span three tool selection regimes: clean tool choice in MetaTool
(3,790 decisions), 16-way API selection with semantically adjacent confusions
in StableToolBench APISelect (3,264), and contextual function calling at 1,153
retained decision points drawn from 478 BFCL Clean-Prefix trajectories. Each source
provides an explicit candidate set and a gold tool identity, making the
base-to-strong action transition directly observable.

H1 uses three base models (Qwen2.5-3B, Qwen2.5-7B \citep{qwen2024qwen25}, and
Llama-3.1-8B \citep{grattafiori2024llama3}); H2--H3
cover all six pairings with DeepSeek-V4-Flash \citep{deepseek2026v4} in non-thinking mode and
Qwen3.5-35B-A3B \citep{qwen2026qwen35}. We refer to the strong configurations as
DeepSeek-V4-Flash and Qwen3.5-35B hereafter. Budget comparisons fix Qwen2.5-7B
as the base model and DeepSeek-V4-Flash as the replacement model, pooled over
the three sources.
The multi-pair analysis measures the stability of H1--H3, while fixing one
base--replacement pair makes the budget comparison interpretable under a shared
token scale and a common set of replacement outcomes.

\subsection{Base-to-Strong Boundary Protocol}

Base model candidate scores use the teacher-forced, length-normalized sequence
log probability in Eq.~\ref{eq:candidate-sequence-score}, followed by the
candidate set softmax in Eq.~\ref{eq:candidate-softmax}. Both models receive
the same query or dialogue context and the same ordered candidate information
available in each evaluation slice. Candidate names are always included; when
the slice includes descriptions, both models receive them. The base action uses
constrained candidate name scoring, while the strong action is a deterministic
JSON choice over those candidates. This holds the available action information
fixed while varying model capacity and decision realization.
Free generation shows broadly similar correctness patterns, while constrained
scoring better supports controlled evaluation at the candidate boundary
(Appendix~D).

\subsection{Selective Escalation Protocol}

For descriptive transition analysis, we pool the three sources within each base
model, convert each LoTIS signal to a percentile rank on that pooled population,
average the four ranks, and form global equal-count quintiles. This orders the
continuous tool boundary spectrum in Figure~\ref{fig:lotis-mechanism-curves}.
Quintiles are used only to describe transition structure; all selective
escalation decisions use held-out calibration thresholds. Table~\ref{tab:high-low-lotis-slices}
uses within-source 20\% tails; Table~\ref{tab:external-signal-generalization}
uses pooled global equal-count tails.

Budgeted escalation uses 10 deterministic hash splits with 40\% fit, 20\%
calibration, and 40\% held-out test data. The split key is the sample ID for
MetaTool and StableToolBench and the trajectory ID for BFCL; metrics and routing
remain decision-point based. Within each source,
fit data define percentile references for LoTIS-based scores, and LearnedGate
additionally fits its ridge regression coefficients on the fit split. Calibration
data choose thresholds per source for every method, and each frozen
threshold is evaluated once on test data; the three held-out test sets are then
micro-pooled. Main operating points target fixed downstream strong model token
fractions on calibration data. Retained-gain sensitivity results choose the
threshold with the smallest routed fraction attaining a target fraction of the
Always-Escalate gain.

We evaluate LoTISGate at a representative 30\% strong-token budget and along
curves from 20\% to 50\%. We compare it with calibrated random routing, ABC-3
cheap-model disagreement, and prompted GLM-Air risk estimation. Random routes a
calibrated random subset. ABC-3 uses
\(1-\max_a M^{-1}\sum_{m=1}^{M}\mathbf{1}[a_m=a]\) over the predictions of
Qwen2.5-7B, Qwen2.5-3B, and Llama-3.1-8B (\(M=3\)); a deterministic sample ID
hash breaks ties among its three agreement levels. GLM-Air is a prompted
GLM-4.5-Air escalation-risk estimator queried once per decision. All methods use the same
base and replacement actions, with thresholds selected at the same calibration
strong-token fractions. The main metric counts downstream strong model tokens;
Appendix~L separately accounts for GLM-Air and ABC-3 routing overhead.

\begin{table}[ht]
\centering
\small
\setlength{\tabcolsep}{1.25pt}
\begin{tabular*}{\columnwidth}{@{\extracolsep{\fill}}llccccc@{}}
\toprule
Model & Dataset & Accuracy & $s_{\mathrm{ent}}$ & $s_{\mathrm{conf}}$ & $s_{\mathrm{mar}}$ & $s_{\mathrm{voc}}$ \\
\midrule
\multirow{3}{*}{Qwen2.5-7B} & MetaTool & 75.25 & .749 & .756 & .753 & .760 \\
 & StableToolBench & 72.70 & .741 & .783 & .776 & .710 \\
 & BFCL & 43.71 & .628 & .645 & .647 & .670 \\
\midrule
\multirow{3}{*}{Qwen2.5-3B} & MetaTool & 62.82 & .765 & .770 & .768 & .736 \\
 & StableToolBench & 60.14 & .622 & .677 & .696 & .583 \\
 & BFCL & 39.72 & .634 & .653 & .650 & .613 \\
\midrule
\multirow{3}{*}{Llama-3.1-8B} & MetaTool & 70.05 & .751 & .783 & .783 & .763 \\
 & StableToolBench & 68.66 & .664 & .747 & .768 & .684 \\
 & BFCL & 35.56 & .657 & .691 & .694 & .686 \\
\bottomrule
\end{tabular*}
\caption{LoTIS predicts base tool selection errors (ROC-AUC). Accuracy is the base model accuracy (\%).}
\label{tab:lotis-error-auc}
\end{table}

\subsection{Metrics}

We evaluate the uncertainty--error relationship using base-error rates and
ROC-AUC for error prediction (H1), and repairability using conditional Repair
among base errors (H2). Conditional Repair and Damage rates, together with
their masses and Net mass, characterize realized transition value (H3).
For budgeted escalation, we report accuracy gain over Base, the fraction of
Always-Escalate accuracy gain retained, strong-token use, and Net count.
Token use is normalized to Always-Escalate within each split, and Net per
100k routed strong model tokens measures the efficiency of escalation.

\section{Analysis}

\subsection{H1: Recovering the Uncertainty--Error Relationship}

\begin{table*}[!t]
\centering
\footnotesize
\setlength{\tabcolsep}{3.8pt}
\renewcommand{\arraystretch}{1.08}
\begin{tabular*}{\textwidth}{@{\extracolsep{\fill}}llrrrrrr@{}}
\toprule
\multirow{2}{*}{Strong model} & \multirow{2}{*}{Dataset}
& \multicolumn{3}{c}{Rates: Low 20\% $\rightarrow$ High 20\%}
& \multicolumn{3}{c}{Masses: Low 20\% $\rightarrow$ High 20\%} \\
\cmidrule(lr){3-5}\cmidrule(lr){6-8}
& & Base error (\%) & Repair (\%) & Damage (\%)
& Repair (\%) & Damage (\%) & Net (pp) \\
\midrule
\multirow{3}{*}{DeepSeek-V4-Flash}
& MetaTool        & 4.7$\rightarrow$52.2  & 11.1$\rightarrow$56.3 & 0.0$\rightarrow$22.9 & 0.5$\rightarrow$29.4  & 0.0$\rightarrow$10.9 & +0.5$\rightarrow$+18.5 \\
& StableToolBench & 6.9$\rightarrow$62.7  & 60.0$\rightarrow$78.2 & 5.9$\rightarrow$14.8 & 4.1$\rightarrow$49.1  & 5.5$\rightarrow$5.5  & $-$1.4$\rightarrow$+43.6 \\
& BFCL            & 21.7$\rightarrow$64.3 & 36.0$\rightarrow$75.0 & 7.2$\rightarrow$24.4 & 7.8$\rightarrow$48.3  & 5.7$\rightarrow$8.7  & +2.2$\rightarrow$+39.6 \\
\midrule
\multirow{3}{*}{Qwen3.5-35B}
& MetaTool        & 4.7$\rightarrow$52.2  & 11.1$\rightarrow$52.8 & 0.0$\rightarrow$18.2 & 0.5$\rightarrow$27.6  & 0.0$\rightarrow$8.7  & +0.5$\rightarrow$+18.9 \\
& StableToolBench & 6.9$\rightarrow$62.7  & 57.8$\rightarrow$72.6 & 2.6$\rightarrow$13.6 & 4.0$\rightarrow$45.6  & 2.5$\rightarrow$5.1  & +1.5$\rightarrow$+40.5 \\
& BFCL            & 21.7$\rightarrow$64.3 & 44.0$\rightarrow$81.1 & 8.9$\rightarrow$12.2 & 9.6$\rightarrow$52.2 & 7.0$\rightarrow$4.3 & +2.6$\rightarrow$+47.8 \\
\bottomrule
\end{tabular*}
\caption{Within-source Low-to-High LoTIS transition profiles by strong model and dataset with Qwen2.5-7B as the base model.}
\label{tab:high-low-lotis-slices}
\end{table*}

Across explicit tool selection boundaries, every LoTIS component has a
base-error ROC-AUC point estimate above 0.5 in all nine base model/source
settings (Table~\ref{tab:lotis-error-auc}). This consistency spans
substantially different base accuracies and error prevalences, but no single
component dominates across all model--source pairs. We therefore use the
composite as a common analysis axis rather than relying on one source-specific
component. Composite LoTIS monotonically orders base-error rate for all three
base models (Figure~\ref{fig:lotis-mechanism-curves}, left), recovering the
established uncertainty--error relationship. Representation controls preserve
this ordering (Appendix~E). Error concentration supplies intervention
opportunities, but does not determine replacement value.

\subsection{H2: Conditional Repairability Beyond Error Risk}

Within base-wrong decisions, conditional Repair increases from Low to High LoTIS regions for all three base models under both strong models
(Figure~\ref{fig:lotis-mechanism-curves}). Because the denominator contains
only base-wrong decisions, greater error prevalence cannot mechanically
produce this increase.

The source-level tails preserve this direction in all six
dataset--strong model comparisons
(Table~\ref{tab:high-low-lotis-slices}), while exposing different boundary
structures. MetaTool moves from a weakly repairable Low region to a
substantially more repairable High region. StableToolBench begins with
relatively high Repair even in its Low region but retains a positive lift.
BFCL combines high error prevalence with a large Repair increase. The two
strong models differ in lift magnitude but not direction. This consistency
matters because Repair is a property of the base--strong model pair and the
selected decision region, not of the base uncertainty score alone. LoTIS
therefore stratifies error composition as well as error frequency.
Letter-ID selection preserves the ordering from Low to High (Appendix~E).
The increase in conditional Repair from Low to High also persists when Qwen2.5-7B and
Llama-3.1-8B use the same JSON output format as DeepSeek-V4-Flash. Among
decisions with valid outputs from both models, this pattern holds in both
initial generations and generations after retries for invalid base outputs
(Appendix~D).

\paragraph{Candidate-boundary controls.}
We test whether observable candidate geometry accounts for this association.
For Qwen2.5-7B escalated to DeepSeek-V4-Flash, we adjust for candidate set
size, gold tool rank, the top-1--gold log-score gap, gold tool name length in tokens, and source fixed effects. Among 2,478 base-wrong decisions, a
one-standard-deviation LoTIS increase remains associated with an adjusted
Repair odds ratio of 1.57 (95\% CI: 1.40--1.76) and an average marginal
effect of \(+9.70\) percentage points. Joint adjustment attenuates the LoTIS
coefficient by 12.4\%; the adjusted association remains positive. The
association has a consistent positive direction across all three sources, with
larger estimated effects on MetaTool and BFCL; complete estimates and
model/source breakdowns appear in Appendices~G and~F.

Conditional Repair concerns only base-wrong decisions. Realized escalation
value must also include transitions from base-correct decisions.

\subsection{H3: Repair--Damage Profiles Yield Positive Net Mass}

The H2 rate shift becomes useful only after combining it with the regional
mix of base outcomes. Equation~\ref{eq:region-masses} shows that high LoTIS
increases Repair mass through both base-error rate and the repairable share
among those errors; the two factors compound in \(er\). Conditional Damage
rate can also increase, but its mass is multiplied by the shrinking
base-correct share, \(1-e\).

This rate--mass distinction is visible in the source-level profiles
(Table~\ref{tab:high-low-lotis-slices}). Repair mass expands sharply in every
High LoTIS region, whereas Damage mass grows more slowly, remains nearly
flat, or decreases depending on the model pair. Under DeepSeek-V4-Flash,
StableToolBench illustrates the distinction: conditional Damage rises from
5.9\% to 14.8\%, while Damage mass remains 5.5\%. In all six
source/strong model comparisons, the High LoTIS region contains more
realized corrections than regressions and has greater Net mass than its Low
counterpart; some boundaries move from nonpositive to strongly positive Net
(Figure~\ref{fig:lotis-mechanism-curves}). The budgeted evaluation tests whether
these transition gains can be retained with fewer strong model tokens.

\subsection{Budgeted Selective Escalation}

\begin{figure}[htbp]
\centering
\includegraphics[width=\columnwidth]{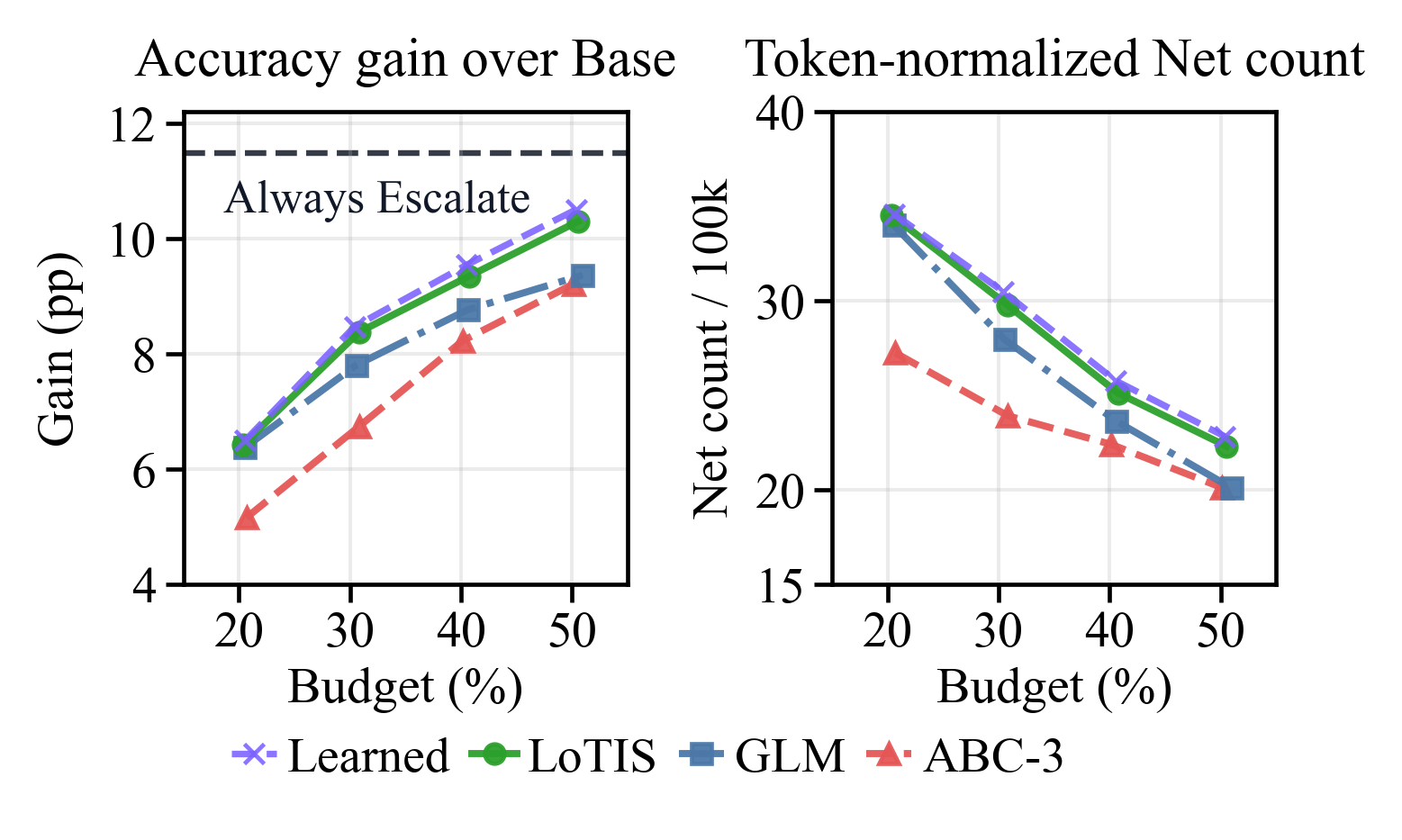}
\caption{Held-out strong-token budget curves. Left: accuracy gain over the shared Base endpoint in percentage points; the dashed line marks the Always-Escalate gain. Right: Net count per 100k routed strong model tokens.}
\label{fig:budget-accuracy}
\end{figure}

The population ordering remains exploitable when strong model use is
limited. Table~\ref{tab:budget-slice} summarizes one operating point, while
Figure~\ref{fig:budget-accuracy} traces the complete behavior from 20\% to
50\%. Calibration data determine each threshold, and the frozen rule is
evaluated once on held-out test data.

\begin{table}[ht]
\centering
\footnotesize
\setlength{\tabcolsep}{1.6pt}
\renewcommand{\arraystretch}{0.90}
\begin{tabular*}{\columnwidth}{@{\extracolsep{\fill}}lrrrrr@{}}
\toprule
Method & Acc. (\%) & Tok. (\%) & Ret. (\%) & Net & Net/100k \\
\midrule
Base & 69.70 & 0.00 & 0.00 & 0.0 & -- \\
LoTISGate & 78.08 & 30.81 & 73.00 & 275.9 & 29.8 \\
LearnedGate & 78.17 & 30.40 & 73.86 & 279.0 & 30.5 \\
GLM-Air & 77.51 & 30.56 & 67.99 & 257.0 & 28.0 \\
ABC-3 & 76.44 & 30.83 & 58.71 & 222.1 & 23.9 \\
Random & 73.22 & 30.19 & 30.62 & 116.0 & 12.8 \\
Always-Escalate & 81.18 & 100.00 & 100.00 & 378.2 & 12.6 \\
\bottomrule
\end{tabular*}
\caption{Representative 30\% strong-token slice with Base and Always-Escalate endpoints; means over ten deterministic splits.}
\label{tab:budget-slice}
\end{table}

At comparable downstream strong-token use, LoTISGate retains 73\% of the
Always-Escalate accuracy gain and exceeds GLM-Air, ABC-3, and Random in
held-out accuracy and Net per 100k strong model tokens. LearnedGate, a
ridge regression fit to the same LoTIS ranks, nearly overlaps the fixed gate,
showing that the useful ordering is already present in the composite.
For LoTISGate, cumulative Net per 100k tokens declines as the budget expands,
which is consistent with lower-ranked additions having lower average
realized transition value. At the representative 30\% operating point,
paired split comparisons preserve LoTISGate's advantage over Random, ABC-3,
and GLM-Air (Appendix~H). LoTISGate reuses base logits, whereas GLM-Air calls
a risk model for every decision and ABC-3 adds two candidate-scoring passes.
Including router tokens raises GLM-Air's counted hosted token use to 93.63\%
of Always-Escalate at this operating point (Appendix~L).

\subsection{Beyond Error Concentration: Region-Specific Transitions}

To test whether the observed utility is explained by error concentration
alone, we rank all 8,207 Qwen2.5-7B-to-DeepSeek-V4-Flash decisions by
composite LoTIS. Each set \(S_b\) contains the highest-ranked decisions whose
cumulative strong model tokens reach 20\%, 30\%, 40\%, or 50\% of the
Always-Escalate total. We preserve
the numbers of base-wrong and base-correct decisions in \(S_b\), but replace
its local transition rates with the pooled rates
\(\bar r=57.83\%\) and \(\bar d=9.02\%\).
The counterfactual Net is
\(N_{\mathrm{wrong}}(S_b)\bar r-N_{\mathrm{correct}}(S_b)\bar d\).

\begin{figure}[htbp]
\centering
\makebox[\columnwidth][c]{%
  \includegraphics[width=0.74\columnwidth]{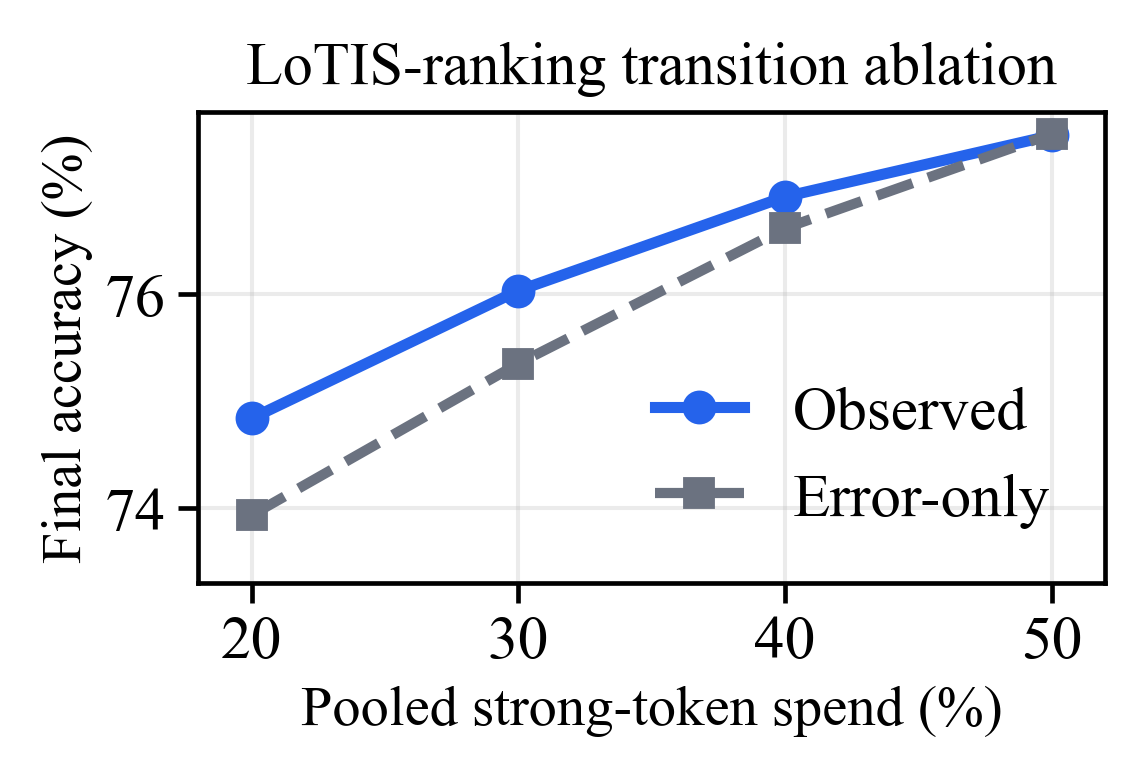}%
}
\caption{Full population LoTIS-ranking transition ablation. Observed and counterfactual curves use the same LoTIS-ranked sets at each cumulative strong-token budget; the counterfactual substitutes pooled Repair/Damage rates, so the accuracy gap isolates region-specific transition structure.}
\label{fig:erroronly-ablation}
\end{figure}

At the 20\% budget, observed Net is 413, compared with 338.8 under the
counterfactual, a difference of 74.2 Net counts. The advantage remains
positive at 30\% and 40\% and closes near 50\%
(Figure~\ref{fig:erroronly-ablation}). Relative to pooled global transition
rates, the earliest high LoTIS regions therefore combine error concentration
with more favorable realized Repair/Damage transitions. This advantage diminishes as the selected population broadens. Complete values appear in Appendix~J.

\subsection{Transition Profiles Beyond Intrinsic LoTIS}

For Qwen2.5-7B \(\rightarrow\) DeepSeek-V4-Flash, we apply the same
decomposition to GLM-4.5-Air risk and ABC-3 cheap-model disagreement. These
scores use information different from
the composite base-logit signal and therefore test whether Repair/Damage
structure is visible under other escalation scores. Each score defines global
equal-count tails over all 8,207 decisions; deterministic decision ID hashes
break ties.

\begin{table}[ht]
\centering
\small
\setlength{\tabcolsep}{0.9pt}
\begin{tabular*}{\columnwidth}{@{\extracolsep{\fill}}ccrrrr@{}}
\toprule
\multirow{2}{*}{Signal} & \multirow{2}{*}{Region}
& \multicolumn{1}{c}{Base error} & \multicolumn{1}{c}{Repair}
& \multicolumn{1}{c}{Damage} & \multicolumn{1}{c}{Net} \\
& & \multicolumn{1}{c}{rate (\%)} & \multicolumn{1}{c}{rate (\%)}
& \multicolumn{1}{c}{rate (\%)} & \multicolumn{1}{c}{mass (pp)} \\
\midrule
\multirow{2}{*}{LoTIS} & Low 20\% & 8.8 & 16.6 & 0.9 & +0.7 \\
 & High 20\% & 53.5 & 72.8 & 18.1 & +30.5 \\
\midrule
\multirow{2}{*}{GLM-Air} & Low 20\% & 16.8 & 55.4 & 7.8 & +2.8 \\
 & High 20\% & 52.9 & 68.7 & 12.5 & +30.4 \\
\midrule
\multirow{2}{*}{ABC-3} & Low 20\% & 16.0 & 44.3 & 3.9 & +3.8 \\
 & High 20\% & 52.2 & 67.4 & 21.0 & +25.2 \\
\bottomrule
\end{tabular*}
\caption{Global pooled Low/High base-error and Repair--Damage profiles for
intrinsic and external escalation scores.}
\label{tab:external-signal-generalization}
\end{table}

The profiles are related but not identical
(Table~\ref{tab:external-signal-generalization}). LoTIS produces the largest
increase in base-error concentration together with a clear conditional
Repair lift. GLM-Air reaches a similar High region Net mass through a
different balance, combining high Repair with lower Damage. ABC-3 also
exhibits an increase in conditional Repair, but its higher High region Damage rate and
slightly lower Repair produce a smaller High region Net mass. Thus, an
escalation score is useful when its
Repair and Damage masses remain favorable together, not merely when it ranks
base errors. Leave-one-source-out evaluation yields positive Net on every
held-out source, but realized token spend and retained gain vary sharply,
showing that a frozen operating threshold remains source dependent
(Appendix~I).

\section{Conclusion}

At tool selection boundaries, higher LoTIS regions contain more errors and a
larger repairable share, so Repair mass grows faster than Damage mass. The
ordering also guides held-out budget allocation. Separately, full population
ranking shows an early-budget advantage over the error-only counterfactual, and
related profiles appear under external escalation scores. For agents that use tools, the useful object is the expected action transition before execution:
whether a stronger model is likely to correct the base model's tool choice
without creating comparable Damage.

%% file: arxiv_appendix_layout.tex
\clearpage
\onecolumn
\setlength{\headheight}{14pt}
\setlength{\headsep}{16pt}
\setlength{\topmargin}{\dimexpr0.70in-1in-\headheight-\headsep\relax}
\setlength{\oddsidemargin}{-0.25in}
\setlength{\evensidemargin}{-0.25in}
\setlength{\textwidth}{7in}
\setlength{\textheight}{9.55in}
\setlength{\footskip}{30pt}
\makeatletter
\@colht=\textheight
\@colroom=\textheight
\vsize=\textheight
\hsize=\textwidth
\linewidth=\textwidth
\columnwidth=\textwidth
\renewcommand{\normalsize}{\@setfontsize\normalsize{10.95}{13.6}}
\renewcommand{\small}{\@setfontsize\small{10}{12}}
\renewcommand{\footnotesize}{\@setfontsize\footnotesize{9}{11}}
\renewcommand{\large}{\@setfontsize\large{12}{14}}
\renewcommand{\Large}{\@setfontsize\Large{14.4}{18}}
\renewcommand{\section}{\@startsection{section}{1}{\z@}
  {-16pt plus -3pt minus -2pt}{7pt}{\large\bfseries\raggedright}}
\renewcommand{\subsection}{\@startsection{subsection}{2}{\z@}
  {-11pt plus -2pt minus -2pt}{5pt}{\normalsize\bfseries\raggedright}}
\renewcommand{\paragraph}{\@startsection{paragraph}{4}{\z@}
  {7pt plus 1pt}{-0.6em}{\normalsize\bfseries}}
\makeatother
\normalsize
\setlength{\parindent}{1em}
\setlength{\parskip}{0pt}
\setlength{\emergencystretch}{1em}
\setlength{\abovedisplayskip}{11pt plus 3pt minus 6pt}
\setlength{\belowdisplayskip}{11pt plus 3pt minus 6pt}
\setlength{\abovedisplayshortskip}{0pt plus 3pt}
\setlength{\belowdisplayshortskip}{6.5pt plus 3.5pt minus 3pt}
\clubpenalty=10000
\widowpenalty=10000
\setlength{\textfloatsep}{16pt plus 3pt minus 2pt}
\setlength{\floatsep}{14pt plus 2pt minus 2pt}
\setlength{\intextsep}{14pt plus 2pt minus 2pt}
\renewcommand{\topfraction}{0.90}
\renewcommand{\bottomfraction}{0.80}
\renewcommand{\textfraction}{0.08}
\renewcommand{\floatpagefraction}{0.72}
\setcounter{topnumber}{3}
\setcounter{bottomnumber}{2}
\setcounter{totalnumber}{5}
\renewcommand{\arraystretch}{1.15}
\setlength{\LTleft}{\fill}
\setlength{\LTright}{\fill}
\setlength{\LTcapwidth}{\textwidth}
\setlength{\LTpre}{12pt}
\setlength{\LTpost}{10pt}
\captionsetup{font=small,labelfont=bf,labelsep=period,justification=justified,singlelinecheck=false,skip=8pt}
\captionsetup[table]{singlelinecheck=true}
\pagestyle{fancy}
\fancyhf{}
\fancyhead[L]{\small Beyond Error Detection}
\fancyfoot[C]{\small\thepage}
\renewcommand{\headrulewidth}{0.3pt}
\raggedbottom

%% file: appendix.tex
\Needspace{5\baselineskip}
\section{Appendix A. Notation and the LoTISGate Procedure}

\Needspace{3\baselineskip}
\subsection{Decision-record notation}

For decision \(i\), the base and strong choices are \(b_i\) and \(s_i\),
and correctness means membership in the gold set \(Y_i\). We use the
main-paper indicators \(R_i\) and \(D_i\) for Repair and Damage; the
aggregate Net count is \(\sum_i(R_i-D_i)\).

Within a selected region \(Q\), conditional Repair and Damage rates use
base-wrong and base-correct decisions as their respective denominators.
If \(e_Q\) is the base-error rate, the corresponding masses are
\(m_R(Q)=e_Qr_Q\) and \(m_D(Q)=(1-e_Q)d_Q\), both measured over all
decisions in the region. Net mass is their difference.

\Needspace{3\baselineskip}
\subsection{LoTIS features}

The four signals are candidate entropy, top-choice uncertainty, margin
ambiguity, and vocabulary entropy, as defined in the main paper.
Vocabulary entropy uses the next-token distribution immediately after the
shared prompt, before any candidate-name token is supplied.

\Needspace{3\baselineskip}
\subsection{LoTISGate procedure}

LoTISGate averages the four within-source percentile ranks without learning
router weights. Fit data define the percentile references; calibration data
select source-specific thresholds. The references and thresholds are frozen
for held-out evaluation under the split protocol in Appendix~B. Single-signal
gates follow the same protocol, as described in Appendix~J.

\Needspace{3\baselineskip}
\subsection{Held-out budget metrics}

For each held-out split, strong-token spend and token saving are computed
relative to Always-Escalate:
\begin{equation}
\mathrm{Spend}=\frac{\sum_{i\in S}u_i}{\sum_i u_i},\qquad
\mathrm{Saving}=1-\mathrm{Spend},
\label{eq:appendix-token-spend}
\end{equation}
where \(u_i\) is the downstream strong-model token cost of decision \(i\),
the denominator sums over all test decisions, and \(S\) is the routed set.
Retained gain is
\begin{equation}
\mathrm{RetainedGain}=\frac{\mathrm{Acc}_{\mathrm{policy}}-\mathrm{Acc}_{\mathrm{base}}}{\mathrm{Acc}_{\mathrm{always}}-\mathrm{Acc}_{\mathrm{base}}}.
\label{eq:appendix-retained-gain}
\end{equation}

\Needspace{5\baselineskip}
\section{Appendix B. Dataset Construction and Splits}

\Needspace{3\baselineskip}
\subsection{Main-paper sources}

The evaluation contains three source families: clean tool-choice decisions from
MetaTool, 16-candidate API-selection decisions from StableToolBench APISelect,
and multi-turn function-selection decisions from BFCL Clean-Prefix. MetaTool
requires the gold tool to appear in the native candidate set and uses sample ID
as the split key. StableToolBench keeps single-gold examples whose candidate API
names are shorter than 15 Qwen2.5 tokens and also splits by sample ID. BFCL
retains 1,153 single-gold decision points from the clean prefixes of 478
trajectories and splits by trajectory ID.

Table~\ref{tab:appendix-data-versions} summarizes the Qwen2.5-7B decision
sets used by the transition and selective-escalation analyses.

\begin{table}[!htbp]
\centering
\small
\setlength{\tabcolsep}{6pt}
\begin{tabular}{@{}lp{0.62\textwidth}r@{}}
\toprule
\multicolumn{1}{@{}c}{Source} & \multicolumn{1}{c}{Paper slice} & \multicolumn{1}{c@{}}{\(N\)} \\
\midrule
MetaTool & Task-2 natural names, descriptions removed & 3,790 \\
STBench & SingleGold, \(K=16\), all candidate names shorter than 15 tokens & 3,264 \\
BFCL & Pre-first-multi-gold prefixes (478 trajectories) & 1,153 \\
\bottomrule
\end{tabular}
\caption{Main-paper dataset slices; \(N\) counts retained decision points.}
\label{tab:appendix-data-versions}
\end{table}

\Needspace{3\baselineskip}
\subsection{StableToolBench APISelect construction}

From the Apache-2.0-licensed StableToolBench records, we retain API-selection
decisions with exactly one gold API. Each 16-candidate set includes the gold
API, at most two near confusions, and deterministic distractors. Requiring
every candidate name to be shorter than 15 Qwen2.5 tokens yields 3,264
decisions, evaluated with Toolname-Mean scoring.

The length filter is used to reduce name-tokenization artifacts. It is applied
before strong-model evaluation.

\Needspace{3\baselineskip}
\subsection{BFCL Clean-Prefix construction}

BFCL trajectories can contain multiple valid next functions. Within each
trajectory, we retain ordered decision points only until the first step whose
gold set is not a singleton; that step and the remaining suffix are excluded.
This yields 1,153 decision points from 478 trajectories. Each retained point is
evaluated as one tool-identity decision using the conversation prefix available
at that point, while trajectory ID determines split assignment.

\Needspace{3\baselineskip}
\subsection{Split protocol}

The default protocol uses 40\% fit, 20\% calibration, and 40\% held-out test splits with 10 deterministic hash seeds for aggregate experiments. Sample-level sources use sample ID as the split key, while multi-turn sources use trajectory ID.

For LoTISGate, percentile references are built only on the fit split; thresholds
and operating points are selected only on the disjoint calibration split; and
held-out test splits are evaluated once. The same split assignment is used for
the selective baselines. All BFCL decisions from one trajectory share a
partition, while metrics and routing are computed over decision points;
trajectory-level hashing can therefore shift realized counts slightly from
40/20/40.

Percentile references and operating thresholds are constructed separately
within each source before the held-out source results are micro-pooled.

\Needspace{5\baselineskip}
\section{Appendix C. Prompt Templates, Candidate Scoring, and Parsing}

\Needspace{3\baselineskip}
\subsection{Constrained candidate-set scoring}

As defined in the main paper, Toolname-Mean scores each candidate name by
its teacher-forced mean token log probability under a shared prompt. The
highest-scoring name is the base choice, and a softmax over candidate scores
defines the LoTIS candidate distribution. Length normalization reduces the
name-length bias of summed log probabilities. Main scoring uses a
4,096-token context limit.

\Needspace{3\baselineskip}
\subsection{Letter-ID scoring}

Letter scoring uses candidate IDs such as A/B/C. It is a controlled diagnostic that makes the decision a short token-level choice: candidates are rendered as ``A. tool name: description'', ``B. tool name: description'', and so on, and the model is constrained to return a JSON object with one valid \texttt{tool\_id}. The next-token distribution over valid IDs is used for Letter diagnostics.

\Needspace{3\baselineskip}
\subsection{Strong model prompt pattern}

Both models receive the query or dialogue context and the ordered candidate
information from the same evaluation slice, including descriptions when
available. The base model scores candidate names as specified above; the strong
model returns one candidate ID in JSON. Appendix~D also evaluates base models
using this JSON output format.

The strong prompt requires exactly one listed candidate. Decoding settings
and the treatment of invalid strong outputs appear in Appendix~K.

\Needspace{3\baselineskip}
\subsection{Output parsing}

Parsing accepts valid JSON with one valid candidate ID, accepts explicit aliases only when they are present in the record, rejects invented IDs or names outside the candidate list, and records parsing status for the free-generation diagnostic.

\Needspace{5\baselineskip}
\section{Appendix D. Free-Generation and Constrained-Scoring Diagnostic}

The primary protocol evaluates a controlled tool-identity boundary. Given the
benchmark candidate set, the base model scores every candidate and selects the
highest-scoring tool. The resulting candidate distribution is required by
candidate entropy, top-choice uncertainty, and margin ambiguity, and it separates
tool-identity uncertainty from output-format and candidate-external generation
errors.

As an interface diagnostic, Qwen2.5-7B also directly generates one tool name
from the query and listed candidates. A generation is valid when it parses to a
candidate in that list; invalid and candidate-external generations count as
incorrect. Panel A of Table~\ref{tab:appendix-freegen} uses the same sample IDs,
candidate identities and order, and gold labels as the corresponding main-paper
evaluation slice.

\Needspace{3\baselineskip}
\subsection{Diagnostic quantities}

The original free-generation/scoring comparison is reported in Panel A.

Let \(F\) be the set of decisions correct under free generation and \(S\) the
set correct under constrained scoring. The two directional overlaps are
\begin{equation}
\Pr(S\mid F)=\frac{|F\cap S|}{|F|},
\qquad
\Pr(F\mid S)=\frac{|F\cap S|}{|S|}.
\label{eq:appendix-freegen-directional}
\end{equation}
The first asks how often a free-generation-correct decision is also
scoring-correct; the second reverses the conditioning. Both accuracies use the
full evaluation population as their denominator.

\begin{table}[!htbp]
\centering
\small
\setlength{\tabcolsep}{5pt}
\textbf{A. Free generation and constrained scoring}\\[2pt]
\begin{tabular}{@{}lrrrrrr@{}}
\toprule
\multicolumn{1}{@{}c}{Dataset} & \multicolumn{1}{c}{\(N\)} & \multicolumn{1}{c}{Valid} & \multicolumn{1}{c}{Free Acc.} & \multicolumn{1}{c}{Scoring Acc.} & \multicolumn{1}{c}{\(\Pr(S\mid F)\)} & \multicolumn{1}{c@{}}{\(\Pr(F\mid S)\)} \\
\midrule
MetaTool & 3,790 & 100.00\% & 73.54\% & 75.25\% & 93.68\% & 91.55\% \\
StableToolBench & 3,264 & 83.95\% & 66.91\% & 72.70\% & 90.52\% & 83.31\% \\
BFCL Clean-Prefix & 1,153 & 99.22\% & 44.23\% & 43.71\% & 96.86\% & 98.02\% \\
\bottomrule
\end{tabular}

\par\medskip
\textbf{B. Matched JSON output format after base-model retries}\\[2pt]
\setlength{\tabcolsep}{5pt}
\begin{tabular}{@{}llrrrrr@{}}
\toprule
\multicolumn{1}{@{}c}{Base model} & \multicolumn{1}{c}{Region} & \multicolumn{1}{c}{\(N\)} & \multicolumn{1}{c}{Base err. (\%)} & \multicolumn{1}{c}{Repair (\%)} & \multicolumn{1}{c}{Damage (\%)} & \multicolumn{1}{c@{}}{Net (pp)} \\
\midrule
Qwen2.5-7B & Low & 1,543 & 9.33 & 22.92 & 0.93 & +1.30 \\
Qwen2.5-7B & High & 1,451 & 36.80 & 65.36 & 16.25 & +13.78 \\
Llama-3.1-8B & Low & 1,635 & 12.11 & 34.85 & 1.53 & +2.87 \\
Llama-3.1-8B & High & 1,628 & 47.05 & 70.23 & 12.41 & +26.47 \\
\bottomrule
\end{tabular}
\caption{Interface diagnostics. Panel A: Qwen2.5-7B on the main-paper slices;
Valid denotes listed-candidate outputs, with invalid generations counted as
incorrect. Panel B: valid JSON choices from both models after up to five
additional base attempts, with DeepSeek-V4-Flash fixed. Low/High are the
original pooled bottom/top 20\%, set before filtering; \(N\) counts retained
decisions. Repair/Damage rates condition on base-wrong/base-correct decisions;
Net mass uses all retained decisions in the region.}
\label{tab:appendix-freegen}
\end{table}

The directional overlaps are substantial in all three sources, although the
interfaces are not identical at the decision level. Constrained scoring is more
accurate on MetaTool and StableToolBench, whereas free generation is slightly
more accurate on BFCL Clean-Prefix. These results support constrained scoring as
a controlled measurement of candidate-boundary uncertainty while showing that
its correctness pattern is broadly shared by direct tool-name generation.

For StableToolBench and BFCL, the two interfaces use identical queries,
candidate descriptions, candidate order, and gold labels. For MetaTool, they use
identical queries, candidate identities and order, and gold labels; the
free-generation prompt retains benchmark descriptions, while the main scoring
slice uses candidate names without descriptions. The MetaTool row therefore
also tests interface robustness across these two candidate representations.

\Needspace{3\baselineskip}
\subsection{Matched JSON output format}

We additionally test Qwen2.5-7B and Llama-3.1-8B with the JSON output format
used by DeepSeek-V4-Flash. The base models receive reconstructed strong-selector
prompts with the same candidate information and order, and the cached strong
responses provide the replacement choices. Both outputs are parsed with the
same candidate-only rules, including uniquely resolvable ID case variants and
exact ID--name concatenations.

For each base model, we retain its original four candidate-scoring LoTIS
signals. Percentile ranks and equal-count quintiles are computed over all
8,207 decisions before selecting outputs that resolve to a listed candidate
for both models. Low and High refer to the original bottom and top quintiles.

The first pass retains 7,075 Qwen decisions and 8,129 Llama decisions. Their
conditional Repair rates rise from 22.30\% to 65.47\% and from 34.85\% to
69.73\%, respectively, from Low to High. Invalid base outputs then receive up
to five additional attempts, each with the preceding invalid response and a
fixed candidate-ID correction. Retrying stops at the first valid choice,
whether correct or incorrect; strong outputs remain unchanged. Panel B shows
the resulting 7,397 Qwen and 8,179 Llama decisions. The Low-to-High conditional
Repair increase is present both before and after these retries. Decoding
settings appear in Appendix~K.

\Needspace{5\baselineskip}
\section{Appendix E. LoTIS Error-Risk and Representation Controls}

\Needspace{3\baselineskip}
\subsection{Composite LoTIS distribution across sources}

\begin{figure}[!htbp]
\centering
\includegraphics[width=\textwidth]{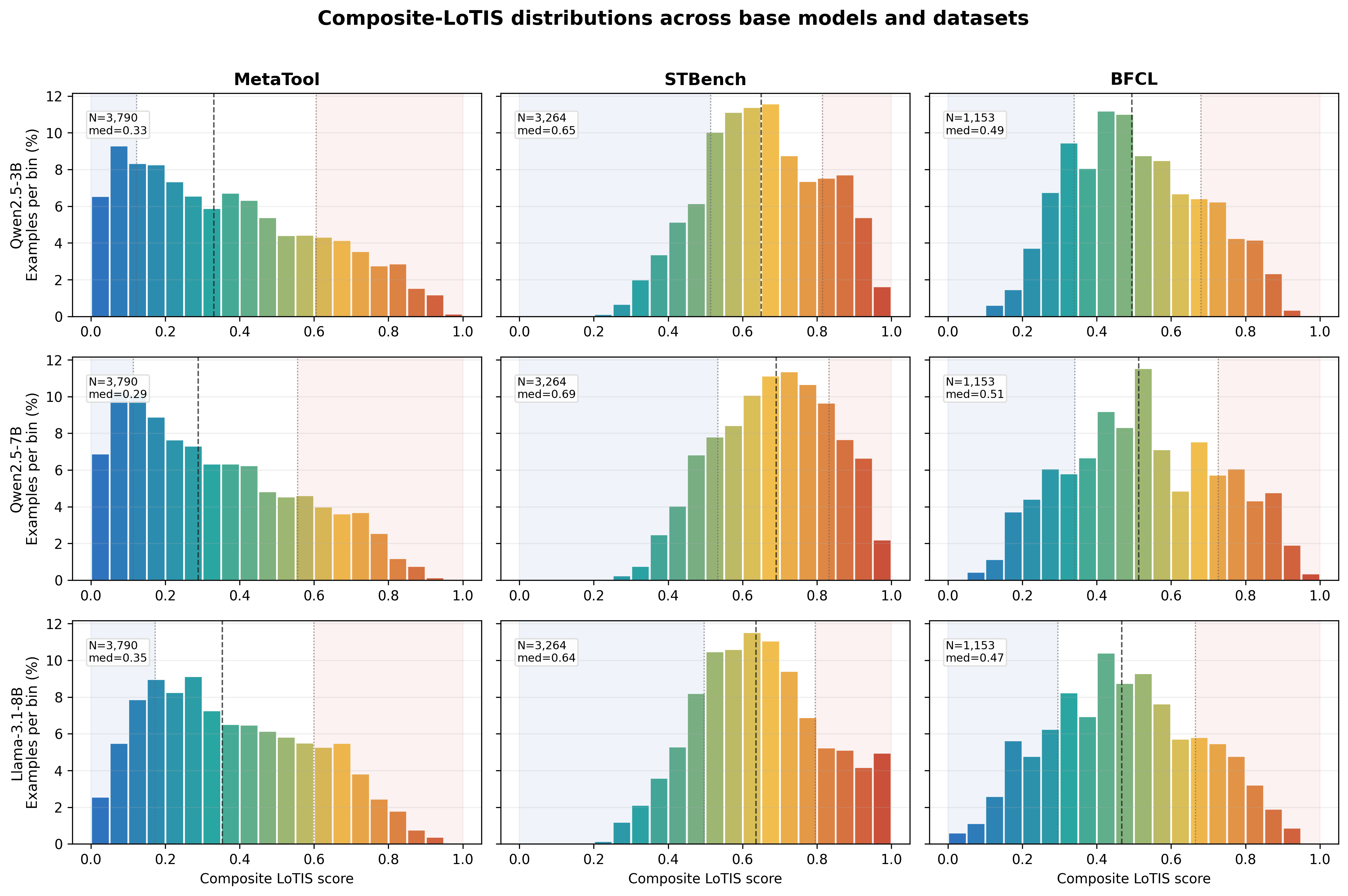}
\caption{Composite LoTIS distributions by base model and source (20-bin
histograms). Dashed lines mark medians; dotted lines mark within-panel 20th and
80th percentiles.}
\label{fig:appendix-lotis-distribution}
\end{figure}

Figure~\ref{fig:appendix-lotis-distribution} shows the composite LoTIS
distribution for each base-model/source pair. Within each base model, the four
signals are percentile-ranked on the pooled population and averaged, as in the
transition analysis. MetaTool contributes more low-LoTIS decisions,
StableToolBench more high-LoTIS decisions, and BFCL a broader middle range.

The transition curves divide this pooled composite into global equal-count
quintiles for each base model, covering low-, middle-, and high-LoTIS regions.

\Needspace{3\baselineskip}
\subsection{Feature-level error-risk pattern}

Across model/source settings, candidate entropy, top-choice uncertainty, margin
ambiguity, and vocabulary entropy all produce base-error AUC point estimates
above 0.5. The strongest feature varies by source, motivating the four-signal
composite rather than reliance on a single entropy measure.

\Needspace{3\baselineskip}
\subsection{Letter diagnostics}

The Letter-ID control tests the stability of the transition pattern when the
base model selects a short candidate ID instead of generating or scoring a
natural multi-token tool name. It contains 7,054 matched Qwen2.5-7B decisions
from MetaTool and StableToolBench APISelect. The strong action is the same
full-candidate DeepSeek action used in the natural-name evaluation, mapped back
to the corresponding candidate ID. Within each source, we percentile-rank
\(s_{\mathrm{ent}}\), \(s_{\mathrm{conf}}\), \(s_{\mathrm{mar}}\), and
\(s_{\mathrm{voc}}\), average them into composite LoTIS, and compare the pooled
Low- and High-LoTIS 20\% regions.

\begin{table}[!htbp]
\centering
\small
\setlength{\tabcolsep}{6pt}
\begin{tabular}{@{}lrr@{}}
\toprule
\multicolumn{1}{@{}c}{Metric} & \multicolumn{1}{c}{Low 20\%} & \multicolumn{1}{c@{}}{High 20\%} \\
\midrule
Base-error rate (\%) & 10.64 & 63.86 \\
Conditional Repair rate (\%) & 60.67 & 68.15 \\
Still-Wrong rate (\%) & 39.33 & 31.85 \\
Conditional Damage rate (\%) & 1.98 & 21.96 \\
Repair mass (\%) & 6.45 & 43.52 \\
Damage mass (\%) & 1.77 & 7.94 \\
Net mass (pp) & +4.68 & +35.58 \\
\bottomrule
\end{tabular}
\caption{Two-source Letter-ID representation control for composite
LoTIS. Conditional Repair and Still-Wrong rates use base-wrong decisions;
conditional Damage rate uses base-correct decisions; masses use all decisions in
the region.}
\label{tab:appendix-letter-control}
\end{table}

The Letter-ID transition pattern agrees with the natural-name mechanism:
high-LoTIS regions contain more base errors, a larger fraction of those errors
are repaired, and Repair mass grows faster than Damage mass. Across the four
individual Letter-ID signals, base-error AUC ranges from 0.724 to 0.792 and
Repair AUC among base errors ranges from 0.578 to 0.600. The Letter format
changes the base decision representation, so this control tests qualitative
transition stability while the natural Toolname-Mean protocol remains the main
evaluation.

\Needspace{5\baselineskip}
\section{Appendix F. Repairability and Transition Diagnostics}

\Needspace{3\baselineskip}
\subsection{MetaTool mechanism examples}

Three sampled MetaTool decisions instantiate the mechanism discussed in the main paper. All examples use Qwen2.5-7B as the base model with Toolname-Mean candidate scoring and DS-V4-Flash in non-thinking mode as the strong model. LoTIS is the mean percentile rank of \(s_{\mathrm{ent}}, s_{\mathrm{conf}}, s_{\mathrm{mar}}\), and \(s_{\mathrm{voc}}\) within MetaTool.

\paragraph{Repair-outcome example.}
In MetaTool sample 00009, the base model selects SSH, while the strong model selects the gold tool RepoTool; this is a Repair outcome and the LoTIS score is 0.924. The top candidate receives only 46.64\% probability, AutoInfra1 receives 9.37\%, and the gold tool RepoTool receives 0.43\%. The diffuse boundary reflects competition among plausible actions; the strong model instead selects RepoTool.

\paragraph{Shared blind spot.}
A low-LoTIS MetaTool sample has LoTIS 0.009. Both the base model and the strong model select create\_qr\_code, while the gold tool is qreator, yielding Still-Wrong. The candidate distribution is sharply concentrated on create\_qr\_code (99.94\%), with themeparkhipster at 0.04\% and qreator at 0.01\%. This sharply concentrated but incorrect boundary corresponds to a shared base--strong failure.

\paragraph{Damage-outcome example.}
A high-LoTIS MetaTool sample has LoTIS 0.993. The base model selects the gold tool copilot, but the strong model switches to ProductSearch, yielding a Damage outcome. The candidate boundary is diffuse: copilot receives 23.78\%, ProductSearch 22.89\%, CarYardBard 14.62\%, and ProductComparison 10.81\%. Escalation can replace an already correct action when the candidate boundary is diffuse.

\Needspace{3\baselineskip}
\subsection{Model/source transition table}

Table~\ref{tab:appendix-full-mechanism} expands the same Low-LoTIS 20\% to
High-LoTIS 20\% comparison over every main base model, strong model, and
dataset. Slices are selected within each base-model/dataset group by the same
four-signal composite LoTIS score computed over that base model's pooled
population. Repair rate is conditioned on base errors, Damage rate on
base-correct decisions, and Net mass is Repair mass minus Damage mass over all
decisions in the slice. In
Table~\ref{tab:appendix-full-mechanism}, DS-V4-Flash denotes
DeepSeek-V4-Flash in non-thinking mode, STBench denotes StableToolBench
APISelect, and Llama-8B denotes Llama-3.1-8B.

\begin{table}[!htbp]
\centering
\fontsize{9.5}{11.5}\selectfont
\setlength{\tabcolsep}{3.5pt}
\begin{tabular}{@{}lllrcccc@{}}
\toprule
\multicolumn{1}{@{}c}{Base model} & \multicolumn{1}{c}{Strong model} & \multicolumn{1}{c}{Dataset} & \multicolumn{1}{c}{\shortstack{Dec./\\region}} & \multicolumn{1}{c}{\shortstack{Base-error rate\\Low/High (\%)}} & \multicolumn{1}{c}{\shortstack{Repair rate\\Low/High (\%)}} & \multicolumn{1}{c}{\shortstack{Damage rate\\Low/High (\%)}} & \multicolumn{1}{c@{}}{\shortstack{Net mass\\Low/High (pp)}} \\
\midrule
\multirow{6}{*}{Qwen2.5-3B}
& \multirow{3}{*}{DS-V4-Flash} & MetaTool & 758 & 10.2 $\rightarrow$ 69.8 & 24.7 $\rightarrow$ 72.2 & 0.3 $\rightarrow$ 16.6 & +2.2 $\rightarrow$ +45.4 \\
& & STBench & 652 & 22.1 $\rightarrow$ 65.0 & 65.3 $\rightarrow$ 80.9 & 2.2 $\rightarrow$ 18.0 & +12.7 $\rightarrow$ +46.3 \\
& & BFCL & 230 & 40.9 $\rightarrow$ 74.8 & 61.7 $\rightarrow$ 67.4 & 19.9 $\rightarrow$ 41.4 & +13.5 $\rightarrow$ +40.0 \\
\cmidrule(lr){2-8}
& \multirow{3}{*}{Qwen3.5-35B} & MetaTool & 758 & 10.2 $\rightarrow$ 69.8 & 15.6 $\rightarrow$ 72.6 & 0.1 $\rightarrow$ 12.2 & +1.5 $\rightarrow$ +47.0 \\
& & STBench & 652 & 22.1 $\rightarrow$ 65.0 & 72.2 $\rightarrow$ 78.5 & 2.4 $\rightarrow$ 17.5 & +14.1 $\rightarrow$ +44.9 \\
& & BFCL & 230 & 40.9 $\rightarrow$ 74.8 & 66.0 $\rightarrow$ 71.5 & 13.2 $\rightarrow$ 22.4 & +19.1 $\rightarrow$ +47.8 \\
\midrule
\multirow{6}{*}{Qwen2.5-7B}
& \multirow{3}{*}{DS-V4-Flash} & MetaTool & 758 & 4.7 $\rightarrow$ 52.2 & 11.1 $\rightarrow$ 56.3 & 0.0 $\rightarrow$ 22.9 & +0.5 $\rightarrow$ +18.5 \\
& & STBench & 652 & 6.9 $\rightarrow$ 62.7 & 60.0 $\rightarrow$ 78.2 & 5.9 $\rightarrow$ 14.8 & -1.4 $\rightarrow$ +43.6 \\
& & BFCL & 230 & 21.7 $\rightarrow$ 64.3 & 36.0 $\rightarrow$ 75.0 & 7.2 $\rightarrow$ 24.4 & +2.2 $\rightarrow$ +39.6 \\
\cmidrule(lr){2-8}
& \multirow{3}{*}{Qwen3.5-35B} & MetaTool & 758 & 4.7 $\rightarrow$ 52.2 & 11.1 $\rightarrow$ 52.8 & 0.0 $\rightarrow$ 18.2 & +0.5 $\rightarrow$ +18.9 \\
& & STBench & 652 & 6.9 $\rightarrow$ 62.7 & 57.8 $\rightarrow$ 72.6 & 2.6 $\rightarrow$ 13.6 & +1.5 $\rightarrow$ +40.5 \\
& & BFCL & 230 & 21.7 $\rightarrow$ 64.3 & 44.0 $\rightarrow$ 81.1 & 8.9 $\rightarrow$ 12.2 & +2.6 $\rightarrow$ +47.8 \\
\midrule
\multirow{6}{*}{Llama-8B}
& \multirow{3}{*}{DS-V4-Flash} & MetaTool & 758 & 4.0 $\rightarrow$ 59.8 & 20.0 $\rightarrow$ 66.2 & 0.5 $\rightarrow$ 14.1 & +0.3 $\rightarrow$ +33.9 \\
& & STBench & 652 & 7.2 $\rightarrow$ 60.7 & 61.7 $\rightarrow$ 78.3 & 3.3 $\rightarrow$ 13.3 & +1.4 $\rightarrow$ +42.3 \\
& & BFCL & 230 & 36.1 $\rightarrow$ 85.2 & 43.4 $\rightarrow$ 68.9 & 3.4 $\rightarrow$ 17.6 & +13.5 $\rightarrow$ +56.1 \\
\cmidrule(lr){2-8}
& \multirow{3}{*}{Qwen3.5-35B} & MetaTool & 758 & 4.0 $\rightarrow$ 59.8 & 20.0 $\rightarrow$ 68.2 & 0.8 $\rightarrow$ 14.4 & +0.0 $\rightarrow$ +35.0 \\
& & STBench & 652 & 7.2 $\rightarrow$ 60.7 & 72.3 $\rightarrow$ 73.2 & 2.0 $\rightarrow$ 10.2 & +3.4 $\rightarrow$ +40.5 \\
& & BFCL & 230 & 36.1 $\rightarrow$ 85.2 & 43.4 $\rightarrow$ 82.1 & 0.0 $\rightarrow$ 20.6 & +15.7 $\rightarrow$ +67.0 \\
\bottomrule
\end{tabular}
\caption{Model/source Low-to-High LoTIS breakdown of base-error rate,
conditional Repair rate, conditional Damage rate, and Net mass.}
\label{tab:appendix-full-mechanism}
\end{table}

High-LoTIS slices show higher conditional Repair rates across all
base-model/strong-model/source combinations. Conditional Damage rates also
often rise, but the joint change in base-error concentration and conditional
Repair produces a larger realized Net mass in every High-LoTIS slice.

\Needspace{3\baselineskip}
\subsection{Single-signal transition curves}

\begin{figure}[!htbp]
\centering
\includegraphics[width=\textwidth]{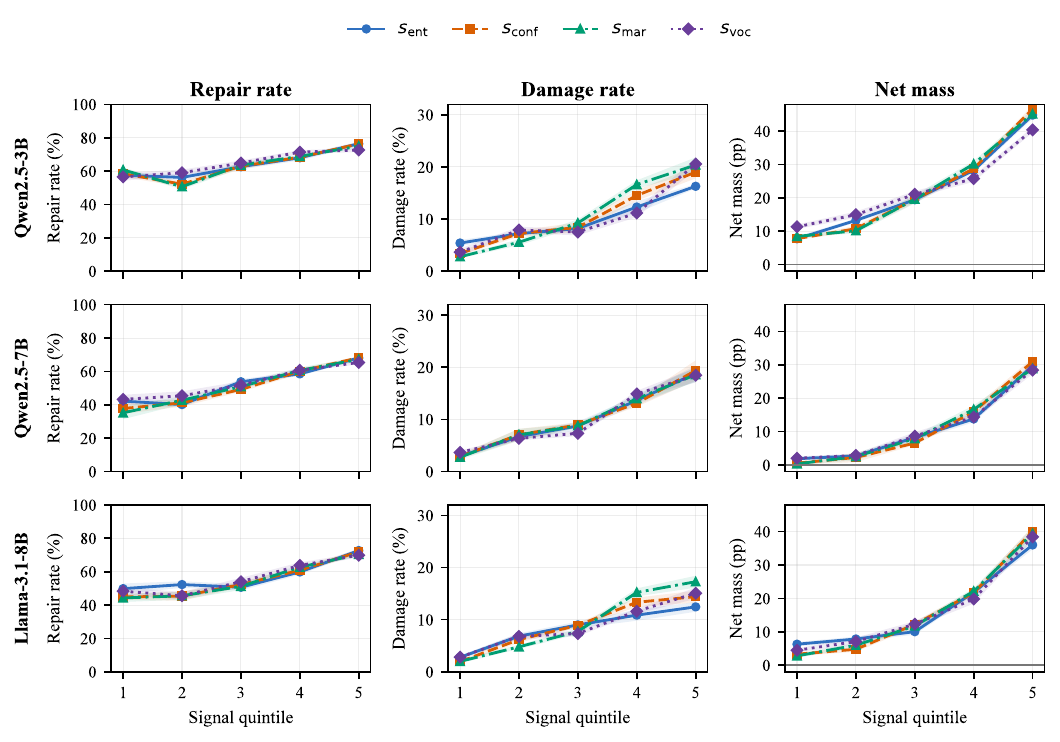}
\caption{Single-signal profiles with DeepSeek-V4-Flash. Rows are base models;
columns show conditional Repair, conditional Damage, and Net mass. Bands are
means $\pm1.96\,\mathrm{SD}/\sqrt{10}$ across ten overlapping held-out splits,
indicating protocol variability rather than independent-sample confidence
intervals.}
\label{fig:appendix-single-signal-curves}
\label{fig:appendix-single-signal-repair}
\label{fig:appendix-single-signal-damage}
\label{fig:appendix-single-signal-net}
\end{figure}

Figure~\ref{fig:appendix-single-signal-curves} replaces the composite LoTIS
score with one signal at a time for each of the three base models, with
DeepSeek-V4-Flash fixed as the strong model. Percentile references are fit on
each split's fit set, and quintiles are formed on held-out test decisions.
The curves summarize ten overlapping deterministic test splits; the caption
specifies the interval calculation.

For bin \(q\), the three plotted quantities are
\begin{align}
r(q)
&= \Pr(C_s=1 \mid C_b=0, i\in q),\\
d(q)
&= \Pr(C_s=0 \mid C_b=1, i\in q),\\
\operatorname{NetMass}(q)
&=100\,\frac{\sum_{i\in q}R_i-\sum_{i\in q}D_i}{|q|}.
\end{align}
Thus the first two panels show conditional Repair and Damage rates, whereas Net
mass is Repair mass minus Damage mass per 100 decisions, matching the main-paper
rate/mass distinction.

\Needspace{5\baselineskip}
\section{Appendix G. Adjusted Repair Association}

\Needspace{3\baselineskip}
\subsection{Candidate-boundary controls}

Using Qwen2.5-7B as the base model and DeepSeek-V4-Flash as the strong model,
we estimate the LoTIS--Repair association among the 2,478 base-wrong decisions
while controlling for four observable properties of the candidate boundary.
For this adjusted association, each LoTIS signal is percentile-normalized
within its complete source before the four ranks are averaged; this removes
between-source score-scale differences. The binary outcome indicates whether
DeepSeek-V4-Flash Repairs the base error. Candidate size is \(\log K\); gold
position is the rank of the highest-scoring valid gold tool; boundary distance is
the top-1--gold log-score gap
\(\log p_{\mathrm{top1}}-\log p_{\mathrm{gold}}\); and name length is the number
of Qwen2.5 tokens in that gold tool name. Continuous predictors are standardized,
and every specification contains source fixed effects.

\begin{table}[!htbp]
\centering
\small
\setlength{\tabcolsep}{6pt}
\begin{tabular}{@{}lcc@{}}
\toprule
\multicolumn{1}{@{}c}{Specification} & \multicolumn{1}{c}{OR [95\% CI]} & \multicolumn{1}{c@{}}{AME (pp) [95\% CI]} \\
\midrule
Source FE only & 1.67 [1.53, 1.84] & +11.12 [9.32, 12.95] \\
Source FE + cand. size & 1.67 [1.53, 1.84] & +11.13 [9.33, 12.95] \\
Source FE + gold rank & 1.67 [1.53, 1.84] & +11.09 [9.26, 12.91] \\
Source FE + score gap & 1.61 [1.46, 1.79] & +10.27 [8.21, 12.26] \\
Source FE + name length & 1.66 [1.51, 1.83] & +10.89 [9.08, 12.75] \\
Source FE + all controls & 1.57 [1.40, 1.76] & +9.70 [7.33, 11.97] \\
\bottomrule
\end{tabular}
\caption{Adjusted LoTIS--Repair association for Qwen2.5-7B to
DeepSeek-V4-Flash (2,478 base errors). All models include LoTIS and source fixed
effects; controls are added individually or jointly as labeled. For a one-SD
LoTIS increase, OR is the Repair odds ratio and AME is the average change in
predicted Repair probability (pp). Brackets are 95\% percentile-bootstrap
confidence intervals from 5,000 source-stratified resamples, with BFCL resampled
by trajectory.}
\label{tab:appendix-adjusted-repair-controls}
\end{table}

Relative to the source-FE baseline coefficient, candidate size changes the LoTIS
coefficient by +0.1\%, while gold rank, tool-name length, and the top-1--gold
score gap attenuate it by 0.3\%, 1.8\%, and 7.5\%, respectively. The score gap
therefore produces the largest one-at-a-time attenuation. Joint adjustment attenuates the coefficient by 12.4\%, while the
LoTIS odds ratio remains 1.57 with a 95\% bootstrap confidence interval above
one. Source-specific jointly adjusted odds ratios with 95\% bootstrap
confidence intervals are
2.17 [1.74, 2.78] on MetaTool, 1.22 [0.98, 1.53] on
StableToolBench, and 1.89 [1.52, 2.41] on BFCL Clean-Prefix. The adjusted
association is positive for MetaTool and BFCL, whereas the StableToolBench
interval includes one.

\FloatBarrier
\Needspace{5\baselineskip}
\section{Appendix H. Budgeted Selective Escalation Results}

\Needspace{3\baselineskip}
\subsection{Pooled main-table construction}

The selective-escalation analyses use Qwen2.5-7B as the base model and
DeepSeek-V4-Flash as the replacement model, pooling MetaTool,
StableToolBench APISelect, and BFCL Clean-Prefix.

For each deterministic split and method, we sum test decisions, routed decisions,
Repair counts, Damage counts, strong-model tokens, and correct predictions across
the three sources. We then compute pooled accuracy, trigger rate, strong-token
spend, retained gain, raw Net count, and token-normalized Net count. The final
table reports mean and standard deviation over the 10 pooled splits.

The main analysis uses matched fixed strong-token budgets. Panel A of
Table~\ref{tab:appendix-routing-summary} reports the same 30\% protocol and
underlying split summaries as the main-paper operating point, together with the
single-signal ablations described in Appendix~J and the additional uncertainty
scores below. Panel B reports the separate
cross-source stress test described in Appendix~I; its protocol differences are
stated explicitly in the table caption and corresponding text.

ABC-3 assigns each decision the disagreement score
\(1-\max_a M^{-1}\sum_{m=1}^{M}\mathbf{1}[a_m=a]\) for \(M=3\) cheap/base
models. The score therefore has three agreement states: all agree, a 2--1
split, and a three-way split. Calibration thresholds and equal-count diagnostic
bins order tied decisions by a deterministic hash of source and sample ID. GLM-Air
returns a continuous 0--100 escalation-risk score from the prompt and parser
specified in Appendix~K.

\Needspace{3\baselineskip}
\subsection{Additional uncertainty-based routing scores}

We adapt G-NLL$_{\mathrm{smt}}$ and semantic entropy (SE) from
\citet{ye2026functioncalling}, and Chow-Average and Chow-Quantile from
\citet{gupta2024cascades}, to the tool-identity setting. All comparisons retain
the same 8,207 decisions, candidate-scoring base actions, strong replacement
actions, invalid-strong fallback, and downstream token records as the main
experiment; only the escalation score changes.

G-NLL$_{\mathrm{smt}}$ sums negative token log probabilities over the
semantically meaningful tokens selected by the published JSON-token rules,
applied to Qwen2.5-7B's first-pass greedy JSON tool choice. SE uses five sampled
JSON choices per decision, groups valid outputs by tool identity, and computes
entropy from normalized group likelihoods. Invalid outputs are grouped by their
raw response strings. These auxiliary generations supply scores only; they do
not replace the base action or filter the evaluation population.
Chow-Average and Chow-Quantile-0 use the cached teacher-forced token log
probabilities of the original selected tool name. Their uncertainty scores are
the negative mean and negative minimum token log probability, respectively;
the latter fixes the quantile at zero.

All four scores use the same ten 40/20/40 splits and source-specific thresholds
calibrated to the 30\% downstream strong-token target. Thresholds are frozen
before test evaluation, and Table~\ref{tab:appendix-routing-summary} reports
realized test spend. Auxiliary generation and scoring costs are excluded from
this downstream-token budget. LoTISGate and Chow-Quantile-0 achieve similar
held-out accuracy, whereas the other adaptations yield lower mean accuracy.
The existing single-signal transition profiles and budgeted gates appear in
Appendix~F and Panel A, respectively.

\Needspace{36\baselineskip}
\begingroup

\fontsize{9.5}{11.5}\selectfont
\setlength{\tabcolsep}{4.5pt}

\begin{longtable}{@{}lrrrrrr@{}}
\multicolumn{7}{@{}l}{\textbf{A. Main-aligned 30\% fixed strong-token budget}\label{tab:appendix-routing-summary}\label{tab:appendix-macro-routing}\label{tab:appendix-boost-transfer}\label{tab:appendix-cross-source-lotisgate}\label{tab:appendix-single-signal-gates}}\\[4pt]
\toprule
\multicolumn{1}{@{}c}{Method} & \multicolumn{1}{c}{Acc. (\%)} & \multicolumn{1}{c}{\shortstack{Strong tok.\\(\%)}} & \multicolumn{1}{c}{Trigger (\%)} & \multicolumn{1}{c}{Ret. (\%)} & \multicolumn{1}{c}{Net} & \multicolumn{1}{c@{}}{Net/100k} \\
\midrule
\endfirsthead
\multicolumn{7}{@{}l}{\textit{Table \thetable\ (continued)}}\\[4pt]
\toprule
\multicolumn{1}{@{}c}{Method} & \multicolumn{1}{c}{Acc. (\%)} & \multicolumn{1}{c}{\shortstack{Strong tok.\\(\%)}} & \multicolumn{1}{c}{Trigger (\%)} & \multicolumn{1}{c}{Ret. (\%)} & \multicolumn{1}{c}{Net} & \multicolumn{1}{c@{}}{Net/100k} \\
\midrule
\endhead

Base & 69.70$\pm$0.81 & 0.00 & 0.00 & 0.00 & 0.0 & -- \\
LoTISGate & 78.08$\pm$0.60 & 30.81$\pm$1.85 & 30.59$\pm$2.06 & 73.00$\pm$3.57 & 275.9$\pm$21.8 & 29.8$\pm$1.3 \\
\quad $s_{\mathrm{ent}}$ only & 77.27$\pm$0.66 & 30.51$\pm$1.98 & 30.49$\pm$2.12 & 65.99$\pm$4.53 & 249.3$\pm$21.6 & 27.2$\pm$1.3 \\
\quad $s_{\mathrm{conf}}$ only & 77.88$\pm$0.66 & 30.53$\pm$2.07 & 30.36$\pm$2.18 & 71.26$\pm$3.68 & 269.3$\pm$21.6 & 29.3$\pm$1.1 \\
\quad $s_{\mathrm{mar}}$ only & 77.52$\pm$0.59 & 31.15$\pm$2.12 & 30.97$\pm$2.16 & 68.15$\pm$3.49 & 257.5$\pm$20.0 & 27.5$\pm$0.8 \\
\quad $s_{\mathrm{voc}}$ only & 77.33$\pm$0.59 & 30.99$\pm$1.58 & 30.71$\pm$1.66 & 66.34$\pm$2.90 & 251.3$\pm$25.6 & 26.9$\pm$1.8 \\
\addlinespace[2pt]
LearnedGate & 78.17$\pm$0.72 & 30.40$\pm$1.42 & 30.01$\pm$1.61 & 73.86$\pm$4.30 & 279.0$\pm$21.3 & 30.5$\pm$1.4 \\
GLM-Air & 77.51$\pm$0.56 & 30.56$\pm$1.34 & 30.15$\pm$1.68 & 67.99$\pm$2.33 & 257.0$\pm$18.5 & 28.0$\pm$1.3 \\
ABC-3 & 76.44$\pm$0.75 & 30.83$\pm$1.48 & 30.64$\pm$1.54 & 58.71$\pm$3.28 & 222.1$\pm$20.6 & 23.9$\pm$1.4 \\
Random & 73.22$\pm$0.69 & 30.19$\pm$1.25 & 30.37$\pm$1.08 & 30.62$\pm$4.07 & 116.0$\pm$19.0 & 12.8$\pm$2.0 \\
\addlinespace[2pt]
G-NLL$_{\mathrm{smt}}$ & 76.84$\pm$0.74 & 30.59$\pm$2.18 & 30.74$\pm$1.86 & 62.10$\pm$4.20 & 235.1$\pm$25.1 & 25.5$\pm$1.9 \\
SE & 76.40$\pm$0.61 & 30.28$\pm$1.89 & 30.26$\pm$1.57 & 58.27$\pm$3.39 & 220.6$\pm$22.5 & 24.2$\pm$2.2 \\
Chow-Average & 77.86$\pm$0.59 & 30.25$\pm$1.73 & 30.21$\pm$1.66 & 71.02$\pm$2.99 & 268.6$\pm$22.0 & 29.5$\pm$1.0 \\
Chow-Quantile-0 & 78.09$\pm$0.56 & 30.42$\pm$1.88 & 30.29$\pm$1.84 & 73.03$\pm$2.95 & 276.2$\pm$22.8 & 30.2$\pm$1.1 \\
\addlinespace[2pt]
Always-Escalate & 81.18$\pm$0.45 & 100.00 & 100.00 & 100.00 & 378.2$\pm$27.2 & 12.6$\pm$0.8 \\
\bottomrule

\multicolumn{7}{@{}l}{\textbf{B. Zero-shot frozen-threshold transfer}}\\[4pt]
\multicolumn{7}{@{}c@{}}{

\begin{tabular}{@{}llrrrrr@{}}
\toprule
\multicolumn{1}{@{}c}{Calibration sources} & \multicolumn{1}{c}{\shortstack{Held-out\\source}} & \multicolumn{1}{c}{\shortstack{Cal. Ret.\\(\%)}} & \multicolumn{1}{c}{\shortstack{Final acc.\\(\%)}} & \multicolumn{1}{c}{\shortstack{Strong tok.\\(\%)}} & \multicolumn{1}{c}{\shortstack{Held-out Ret.\\(\%)}} & \multicolumn{1}{c@{}}{Net} \\
\midrule
MetaTool + STBench & BFCL & 80.10 & 54.03 & 29.65 & 36.84 & 119 \\
BFCL + STBench & MetaTool & 80.12 & 78.68 & 17.86 & 51.59 & 130 \\
BFCL + MetaTool & STBench & 80.00 & 83.12 & 97.06 & 99.71 & 340 \\
\bottomrule
\end{tabular}
}\\[3pt]
\end{longtable}
\nopagebreak[4]
\captionof*{table}{\textbf{Table~\thetable.}\enspace Selective-escalation results. Panel A extends the main 30\%
calibration-token protocol; entries are means $\pm$ sample SD over ten
deterministic held-out splits. Indented rows use individual LoTIS signals.
G-NLL$_{\mathrm{smt}}$, SE, and Chow adapt routing scores while retaining the
same base and strong actions and calibration target; token spend excludes
auxiliary scoring. Panel B transfers frozen references and one threshold from
two complete pooled sources to the third, targeting at least 80\% retained gain
on calibration sources only. Cal. Ret. and Held-out Ret. report achieved
retention on calibration and unseen sources, respectively.}

\endgroup

\Needspace{3\baselineskip}
\subsection{Paired split uncertainty at the 30\% budget point}

The main budget curve compares methods at matched held-out strong-token
budgets. To quantify the stability of the 30\% budget point, we compute paired
differences over the same 10 deterministic split IDs and bootstrap those split
summary differences with replacement. The intervals summarize variation across these overlapping splits. All differences
are LoTISGate minus the comparator; positive strong-token difference means LoTISGate
spent more downstream strong-model tokens.

\begin{table}[!htbp]
\centering
\small
\setlength{\tabcolsep}{6pt}
\begin{tabular}{@{}lcccc@{}}
\toprule
\multicolumn{1}{@{}c}{Comparison} & \multicolumn{1}{c}{\shortstack{Acc. diff.\\(pp)}} & \multicolumn{1}{c}{\shortstack{Strong-token diff.\\(pp)}} & \multicolumn{1}{c}{Net-count diff.} & \multicolumn{1}{c@{}}{Net/100k diff.} \\
\midrule
LoTISGate -- Random & \shortstack{4.86\\{[4.54, 5.16]}} & \shortstack{0.62\\{[-1.02, 2.34]}} & \shortstack{159.90\\{[149.30, 169.70]}} & \shortstack{17.00\\{[15.87, 18.11]}} \\
LoTISGate -- ABC-3 & \shortstack{1.63\\{[1.31, 1.99]}} & \shortstack{-0.02\\{[-0.92, 0.80]}} & \shortstack{53.80\\{[43.20, 65.50]}} & \shortstack{5.85\\{[4.79, 6.99]}} \\
LoTISGate -- GLM-4.5-Air & \shortstack{0.57\\{[0.34, 0.82]}} & \shortstack{0.25\\{[-0.61, 0.99]}} & \shortstack{18.90\\{[11.30, 27.10]}} & \shortstack{1.82\\{[0.87, 2.86]}} \\
\bottomrule
\end{tabular}
\caption{Paired LoTISGate-minus-comparator differences at the 30\%
calibration-token target: means with bracketed 95\% percentile-bootstrap
intervals from 20{,}000 resamples of ten paired, overlapping split summaries.
These describe protocol stability, not independent-sample uncertainty.}
\label{tab:appendix-paired-split-bootstrap}
\end{table}

\FloatBarrier
\Needspace{5\baselineskip}
\section{Appendix I. Cross-Source LoTISGate Transfer}

\Needspace{3\baselineskip}
\subsection{Leave-one-source-out evaluation}

As a source-transfer stress test, we pool the complete records from two source
families as the calibration population. For each raw LoTIS feature, one sorted
reference distribution is built from this pooled two-source population. The
same four references transform both the calibration decisions and the unseen
third-source decisions; their four percentile ranks are then averaged. One
threshold is selected on the micro-pooled two-source population as the smallest
high-score prefix retaining at least 80\% of its Always-Escalate gain. The
references and threshold are frozen before application to the held-out source.

This transfer test differs from the main fixed-budget protocol by design: it
uses complete two-source calibration populations, a single threshold, and an
80\% retained-gain target rather than ten source-specific 30\% token-budget
splits. Panel B of Table~\ref{tab:appendix-routing-summary} reports both the
achieved calibration retention and the realized held-out value. Calibration
retention remains between 80.00\% and 80.12\%, confirming that threshold
selection meets its intended target.

After transfer, realized retention ranges from 36.84\% to 99.71\%, while
strong-token spend ranges from 17.86\% to 97.06\%. The BFCL and MetaTool
transfers retain 36.84\% and 51.59\% of the available gain at 29.65\% and
17.86\% token spend, respectively. The StableToolBench transfer retains
99.71\% but spends 97.06\%, approaching Always-Escalate behavior. Every
held-out source yields a positive Net count, but the frozen gate maps to
markedly different operating points. Cross-source operating-point calibration
therefore remains strongly source dependent.

\Needspace{5\baselineskip}
\section{Appendix J. Budget Sensitivity and Transition Ablations}

\Needspace{3\baselineskip}
\subsection{Fixed-budget sensitivity}

Fixed-budget sensitivity uses calibration targets of 20\%, 30\%, 40\%, and 50\% of
downstream strong-model tokens. Each selected threshold is frozen and evaluated
once on held-out test splits over the pooled Qwen2.5-7B sources. The plotted
horizontal coordinate is realized held-out strong-token spend; Panel A of
Table~\ref{tab:appendix-routing-summary} provides the corresponding 30\%
numerical operating point.

\Needspace{3\baselineskip}
\subsection{Single-signal LoTISGate ablation}

The single-signal gate check uses the same Qwen2.5-7B pooled sources,
40/20/40 splits, fit-set percentile references, source-specific calibration
thresholds, and 30\% strong-token target as the main LoTISGate operating point.
Only the ranking score changes: each variant uses one percentile-ranked LoTIS
signal. The indented rows in Panel A of
Table~\ref{tab:appendix-routing-summary} report the resulting absolute metrics
alongside the composite gate. Top-1 uncertainty is the strongest individual
gate; the fixed composite exceeds all four single-signal gates in held-out
accuracy, retained gain, Net count, and token-normalized Net. Appendix F provides the corresponding single-signal
conditional Repair-rate, conditional Damage-rate, and Net-mass curves with
split-level intervals.

\Needspace{3\baselineskip}
\subsection{LearnedGate linear LoTIS check}

LearnedGate predicts the per-decision accuracy change from the same four percentile-ranked LoTIS inputs as LoTISGate,
\begin{equation}
\phi(x)=[s_{\mathrm{ent}},s_{\mathrm{conf}},s_{\mathrm{mar}},s_{\mathrm{voc}}],
\label{eq:appendix-learnedgate-features}
\end{equation}
and fits a ridge-linear score on the fit split with target \(y=C_s-C_b\), fixed
\(\alpha=1.0\), and an unregularized intercept. Repair-outcome decisions therefore have
target \(+1\), Damage-outcome decisions have target \(-1\), and Keep-Correct or
Still-Wrong decisions have target 0. The fitted score is thresholded on the
calibration split using the same target-retained-gain and fixed-budget protocols
as LoTISGate.

LearnedGate closely tracks LoTISGate across budgets. At the representative 30\%
calibration strong-token budget in Panel A of
Table~\ref{tab:appendix-routing-summary}, LearnedGate gives 78.17\% accuracy and
279.0 Net counts, compared with 78.08\% accuracy and 275.9 Net counts for
LoTISGate. The small difference indicates that linear fitting adds little at
this operating point; the equal-weight composite already captures most of the
useful ordering.

\Needspace{3\baselineskip}
\subsection{Error-only transition ablation}

The error-only transition ablation is a full-population ranking diagnostic.
The three Qwen2.5-7B sources are pooled, composite LoTIS is computed for all
8,207 decisions, and the decisions are ranked from high to low. The
highest-ranked decisions are selected until their cumulative strong-model tokens
reach 20\%, 30\%, 40\%, or 50\% of the Always-Escalate total. The counterfactual preserves the number of
base-wrong and base-correct decisions in each selected set while replacing its
own Repair and Damage rates with global transition rates.

\begin{table}[!htbp]
\centering
\small
\setlength{\tabcolsep}{5pt}
\begin{tabular}{@{}rrrrrrrrr@{}}
\toprule
\multicolumn{1}{@{}c}{\shortstack{Strong-token\\spend}} & \multicolumn{1}{c}{\shortstack{Base err.\\(\%)}} & \multicolumn{1}{c}{\shortstack{Obs.\\Repair}} & \multicolumn{1}{c}{\shortstack{Obs.\\Damage}} & \multicolumn{1}{c}{\shortstack{Obs.\\Net}} & \multicolumn{1}{c}{\shortstack{CF\\Repair}} & \multicolumn{1}{c}{\shortstack{CF\\Damage}} & \multicolumn{1}{c}{\shortstack{CF\\Net}} & \multicolumn{1}{c@{}}{\shortstack{Obs. $-$ CF\\Net}} \\
\midrule
20\% & 59.65 & 489 & 76  & 413 & 378.8 & 40.0  & 338.8 & +74.2 \\
30\% & 52.86 & 658 & 147 & 511 & 528.6 & 73.5  & 455.0 & +56.0 \\
40\% & 48.53 & 807 & 224 & 583 & 669.7 & 110.8 & 558.8 & +24.2 \\
50\% & 44.36 & 929 & 299 & 630 & 784.7 & 153.6 & 631.1 & $-1.1$ \\
\bottomrule
\end{tabular}
\caption{Full-population error-only transition ablation.
Observed and counterfactual (CF) counts share the same LoTIS-ranked sets; CF
replaces regional Repair/Damage rates with pooled rates.}
\label{tab:appendix-erroronly-transition-ablation}
\end{table}

Let
\begin{equation}
\begin{aligned}
\bar r&=\Pr(C_s=1\mid C_b=0),\\
\bar d&=\Pr(C_s=0\mid C_b=1).
\end{aligned}
\label{eq:appendix-global-transition-rates}
\end{equation}
These rates are computed over the pooled Qwen2.5-7B-to-DeepSeek-V4-Flash evaluation population.
Across its 8,207 decisions, 1,433 of 2,478 base errors are repaired and 517 of
5,729 base-correct decisions are damaged. Hence
\(\bar r=57.83\%\) and \(\bar d=9.02\%\). For a LoTIS-ranked selected set \(S\), the observed Net count is
\begin{equation}
\mathrm{Net}_{\mathrm{obs}}(S)=\sum_{i\in S}(R_i-D_i).
\label{eq:appendix-observed-net}
\end{equation}
The error-only transition counterfactual is
\begin{equation}
\mathrm{Net}_{cf}(S)
=N_{\mathrm{wrong}}(S)\bar r-N_{\mathrm{correct}}(S)\bar d.
\label{eq:appendix-counterfactual-net}
\end{equation}
This removes region-specific Repair/Damage rate structure while retaining the base-error opportunity selected by the LoTIS ranking.

At 20\% and 30\% strong-token spend, the observed Net exceeds the
counterfactual by 74.2 and 56.0 counts. The gap narrows to 24.2 at 40\% and
vanishes at 50\%. Region-specific transition structure therefore contributes
beyond error concentration in the earliest high-LoTIS ranking regions, while
broader selected sets are increasingly explained by global error opportunity.

\Needspace{5\baselineskip}
\section{Appendix K. Implementation and Reproducibility}

\Needspace{3\baselineskip}
\subsection{Models and decoding settings}

The base models are Qwen2.5-3B-Instruct, Qwen2.5-7B-Instruct, and
Llama-3.1-8B-Instruct, evaluated locally in BF16 without quantization.
Main-paper candidate scoring uses no sampling.

DeepSeek-V4-Flash was accessed through the DeepSeek API from May 23--31,
2026, using request alias \texttt{deepseek-chat} and served deployment
\texttt{deepseek-v4-flash}. Qwen3.5-35B-A3B and GLM-4.5-Air were accessed
through Alibaba Cloud Model Studio as \texttt{qwen3.5-35b-a3b} and
\texttt{glm-4.5-air} on June 10 and June 11, 2026, respectively.
Hosted calls use temperature 0, disabled thinking, JSON output, and a
96-token completion limit.

\Needspace{3\baselineskip}
\subsection{Supplementary generation settings}

The matched-JSON controls in Appendix~D use native base-model chat
templates, BF16 weights, greedy decoding, untruncated prompts, and a
96-token completion limit. JSON-object constraints do not restrict the
candidate ID to an enumeration. Correction attempts use the same settings.

For Appendix~H, G-NLL$_{\mathrm{smt}}$ scores the first greedy Qwen2.5-7B
JSON output. SE draws five JSON outputs per decision at temperature 1
without top-p or top-k truncation, with the same completion limit. Both
scores use raw, unmasked teacher-forced token log probabilities, excluding
EOS and padding. Grouping and invalid-output handling are specified in
Appendix~H.

\Needspace{3\baselineskip}
\subsection{Evaluation and fallback}

Invalid strong outputs retain the base action. All DeepSeek requests
completed, with 14 BFCL parse failures; Qwen3.5-35B-A3B had six API failures
and 16 total parse failures. The Always-Escalate endpoint includes this
fallback policy. Token accounting uses provider-reported usage where
available.

GLM-4.5-Air estimates risk from the query or dialogue context, candidate
tools, and base-selected tool, without gold labels, strong outputs, model
probabilities, or LoTIS features. It returns a 0--100 risk score; all 8,207
outputs parsed successfully.

\Needspace{3\baselineskip}
\subsection{Computing resources}

Main base-model scoring used an NVIDIA GeForce RTX 4090. Supplementary
Qwen JSON generation, G-NLL$_{\mathrm{smt}}$ scoring, and SE sampling used
an NVIDIA RTX PRO 6000 Blackwell Server Edition GPU. Routing and statistical
analyses use the recorded decisions offline.

\Needspace{5\baselineskip}
\section{Appendix L. Cost Accounting and Calibration}

\Needspace{3\baselineskip}
\subsection{Routing overhead at the main operating point}

Table~\ref{tab:appendix-cost-accounting} expands the same representative 30\%
fixed strong-token operating point as the main paper and Appendix~H. Shared
Qwen2.5-7B base candidate scoring is common to every row. LoTISGate reuses the
resulting logits, LearnedGate adds only an offline ridge fit and CPU score, and
Random uses a deterministic hash score; none requires another language-model
call at inference.

GLM-Air is queried once for every held-out decision. Its logged prompt and
completion usage is \(1.90\mathrm{M}\pm0.03\mathrm{M}\) tokens per split, or
\(63.07\%\pm0.30\%\) of the Always-Escalate downstream strong-model-token
total. Adding this usage to the main-point downstream spend within each split
gives \(93.63\%\pm1.32\%\) counted hosted tokens. ABC-3 instead evaluates every
held-out decision with Qwen2.5-3B and Llama-3.1-8B in addition to the shared
Qwen2.5-7B base. This is exactly two extra full-population teacher-forced
candidate-scoring passes, averaging 6,584 critic-decision evaluations per split.
Each pass processes the prompt and every candidate name during likelihood scoring. The original local records
do not expose provider-style usage fields, so Table~\ref{tab:appendix-cost-accounting}
reports the two additional model passes directly.

For the additional scores in Appendix~H, the Chow variants reuse cached token
probabilities of the selected candidate name. G-NLL$_{\mathrm{smt}}$ uses one
auxiliary greedy JSON generation per decision, while SE uses five sampled
generations and their likelihood evaluations. These local computations are
separate from the downstream strong-model tokens reported in Table~\ref{tab:appendix-routing-summary}.

\begin{table}[!htbp]
\centering
\small
\setlength{\tabcolsep}{6pt}
\begin{tabular}{@{}lrrcc@{}}
\toprule
\multicolumn{1}{@{}c}{Method} & \multicolumn{1}{c}{Acc. (\%)} & \multicolumn{1}{c}{Strong tok. (\%)} & \multicolumn{1}{c}{Router overhead} & \multicolumn{1}{c@{}}{Hosted total (\%)} \\
\midrule
Base & 69.70 & 0.00 & 0.00\% & 0.00 \\
LoTISGate & 78.08 & 30.81 & 0.00\% & 30.81 \\
LearnedGate & 78.17 & 30.40 & 0.00\% & 30.40 \\
GLM-Air & 77.51 & 30.56 & 63.07\% & 93.63 \\
ABC-3 & 76.44 & 30.83 & 2 passes & -- \\
Random & 73.22 & 30.19 & 0.00\% & 30.19 \\
Always-Escalate & 81.18 & 100.00 & 0.00\% & 100.00 \\
\bottomrule
\end{tabular}
\caption{Routing costs at the main 30\% calibration-token target. Token
percentages are relative to Always-Escalate downstream tokens. Entries are
ten-split means; $\pm$ values in the accompanying text denote sample SD. Hosted
totals add router and downstream tokens. ABC-3's two extra full-population
candidate-scoring passes are reported separately; its hosted total is
unavailable.}
\label{tab:appendix-cost-accounting}
\label{tab:appendix-cost-accounting-dataset}
\end{table}